\documentclass{article}
\usepackage{iclr2027_conference,times}
\usepackage{amsmath,amssymb,graphicx,booktabs,multirow}
\usepackage[table]{xcolor}
\usepackage{xurl,hyperref}
\usepackage{caption}
\usepackage{microtype,xspace}
\usepackage{enumitem,array,placeins,needspace}
\usepackage{xcolor}
\definecolor{oursblue}{RGB}{236,244,250}
\definecolor{backbonegray}{RGB}{234,237,240}
\newcommand{\method}{CoGCo\xspace}

\newcommand{\clip}{\operatorname{clip}}

\title{CoGCo: \textbf{Co}dec \textbf{G}uided Training-free Video-LLM Token \textbf{Co}mpressor}
\author{
\parbox{\textwidth}{
\raggedright
\textbf{
Yidan~Shen$^{1}$, Edward~Ratner$^{1}$, Zhipeng~Cai$^{2}$,
Aakash~Agarwal$^{1}$, Daryl~Alfaro$^{1}$, Yu~Wen$^{1}$,
Xin~Fu$^{1}$, Renjie~Hu$^{1}$
}\\[0.5em]
\normalfont
$^{1}$University of Houston, USA
$^{2}$Facebook, USA
}
}

\iclrfinalcopy
\begin{document}
\maketitle

\vspace{-5mm}

\begin{abstract}
Video Large Language Models (Video LLMs) process thousands of visual tokens from sampled frames, making redundant video representations a major source of inference cost. Training-free video token compression must preserve persistent scene context and subtle temporal changes, yet token saliency alone does not reveal which information requires an additional representative. We present \method, which exploits the structure of standard video codecs to separate these complementary responsibilities. Reference-frame tokens establish semantic anchors through attention- and diversity-aware selection, supplemented by reference locations supported by subsequent updates. 
Prediction-frame selection combines camera-compensated motion vectors, residuals, and within-frame diversity to preserve complementary temporal evidence. It excludes a small fraction of the highest-attention tokens from independent selection, as our analysis suggests that such features primarily capture overall semantic context rather than fine-grained updates.
Moreover, we leverage codec frame packets to efficiently allocate the token budget.
Across five benchmarks and five backbones, \method achieves higher aggregate accuracy than the SOTA training-free compression baselines at evaluated retention settings of 15\%, 20\%, and 25\%. 
\end{abstract}

\section{Introduction}

Video Large Language Models (Video LLMs) have emerged as a powerful paradigm for understanding dynamic visual content, enabling video question answering, fine-grained motion reasoning, and long-video analysis ~\citep{li2024llavaonevision,zhang2024llavavideo,bai2025qwen3vl,wang2025internvl35}. Most existing Video LLMs process videos through a frame-based paradigm: they sample RGB frames from a video, encode each frame into patch-level visual features, project them into the language-model space, and concatenate the resulting visual tokens with text tokens for autoregressive reasoning. While effective, this paradigm causes the visual context to grow rapidly with the number of sampled frames. Longer or more densely sampled videos can therefore introduce thousands of visual tokens, substantially increasing prefilling and memory costs. Efficiently reducing redundant visual tokens is therefore critical to scaling Video LLMs toward longer and finer-grained video understanding.

\begin{figure*}[t]
    \centering
    \includegraphics[width=\textwidth]{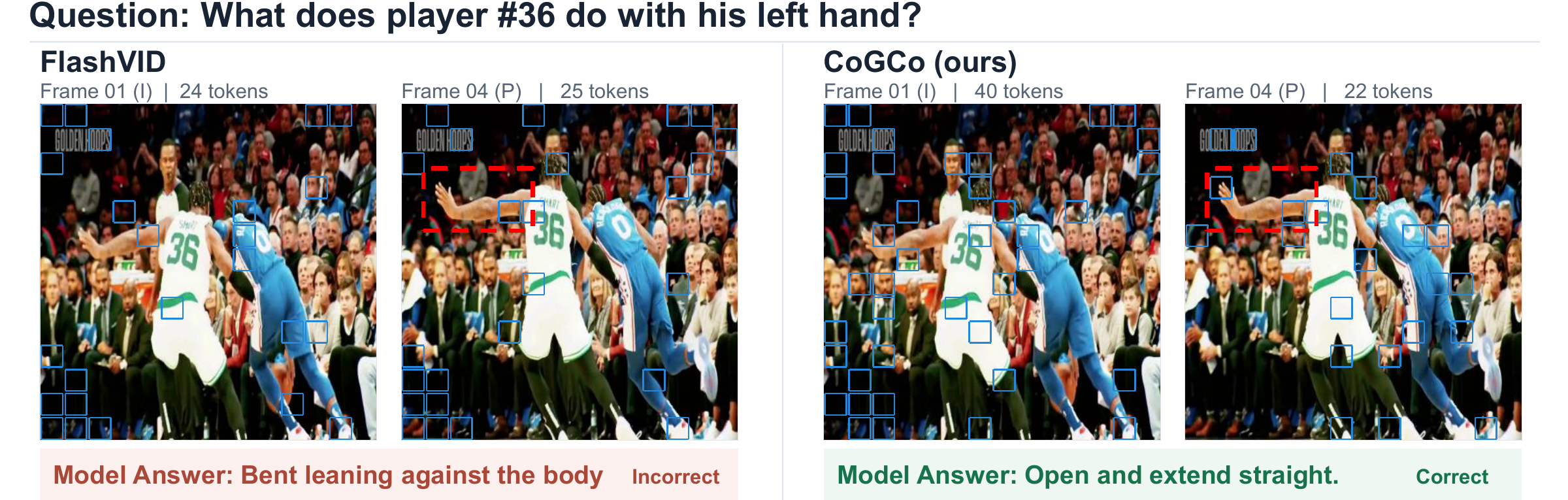}
    \caption{\textbf{Token selection visualization at 10\% retention.} FlashVID fails to select tokens in the hand region.}
    \label{fig:selection_visual}
\vspace{-2mm}
\end{figure*}

This bottleneck has motivated growing interest in visual token compression, particularly training-free approaches that reduce inference cost while keeping increasingly large pretrained Video LLMs unchanged. Existing methods broadly follow two strategies. One line identifies redundant tokens from model-internal semantic signals, such as attention, visual features, or token similarity, and prunes or merges less informative tokens~\cite{chen2024fastv,yang2025visionzip,huang2024prunevid,shen2025fastvid}. While effective at preserving semantically important content, these signals do not explicitly indicate whether the content has changed or has already been sufficiently represented over time, as shown in Figure~\ref{fig:selection_visual}. A second line more explicitly exploits cross-frame redundancy through temporal grouping, similarity-based merging, adaptive token allocation, or feature-derived temporal structures~\cite{fu2025framefusion,hyun2025sttm,shao2025holitom,yuan2026unicomp,ju2026forestprune,fan2026flashvid,tao2024dycoke}. However, the temporal relationships used for compression are still largely inferred from learned visual representations, making it difficult to explicitly distinguish information that should persist across frames from genuinely new temporal updates. Consequently, existing methods remain centered on model-derived notions of importance and redundancy, providing limited explicit guidance on what should persist as reference context and what should receive additional representation as a temporal update.

We note that video codecs used in standards such as H.264/AVC provide a natural and efficient cue of visual information over time. Modern codecs preserve self-contained reference content while exploiting inter-frame predictability to represent subsequent frames through prediction, motion, and residual corrections ~\cite{wiegand2003h264,itu2020h264}. This structure is particularly well suited to video token compression. Reference I frames provide stable visual context for preserving important semantic appearance. Predictive P frames, which are encoded by referencing preceding frames through motion-compensated prediction and residual corrections, further organize visual information according to its temporal role: what persists as semantic context and what constitutes a new update over time. It therefore provides a richer, video-native cue of semantic information that captures not only \emph{what is important}, but also \emph{what is already represented} and \emph{what has changed}. This distinction is crucial for video compression: a salient object may remain important throughout a sequence, yet repeatedly preserving its unchanged appearance contributes little new information; conversely, a small object motion, local state change, or action transition may have modest frame-level saliency while providing critical evidence for temporal reasoning. Codec prediction naturally distinguishes these cases by reusing predictable appearance while exposing temporal updates through motion and residuals. Moreover, because codec is derived from the video itself rather than from any particular model representation, it provides a model-independent temporal organization that can be readily applied across different Video LLM backbones.

However, codec evidence and visual-token features describe video content from different perspectives: codec cues are spatially and temporally grounded, whereas visual features become contextualized through the visual encoder. Although each visual token remains associated with a spatial position, its feature is therefore not confined to the local content of the corresponding image patch. Our analysis suggests that some high attention features primarily capture broad semantic context rather than localized information. Such features are useful for establishing I-frame semantic anchors, but repeatedly allocating independent P-frame tokens to them can consume capacity better used for complementary updates. This motivates treating semantic reference context and predictive update evidence according to their distinct roles rather than applying a uniform selection criterion.

Based on this insight, we propose \method{}, a training-free visual token
compression framework that organizes existing semantic tokens around
codec reference--update roles. \method{} comprises four main
components: \textbf{(1) Codec-guided token selection.} I-frames provide
attention-guided, diverse appearance anchors, while residual cues and
camera-compensated motion expose P-frame update candidates for 
within-frame selection. To reserve capacity for fine-grained
updates, we exclude a small fraction of the high-attention P-frame
positions from selection.
\textbf{(2) Codec Packet-aware budget allocation.} Packet-aware
allocation coordinates appearance and update budgets. 
\textbf{(3) Global Completion} then fills the remaining budget globally.
\textbf{(4) Codec-guided token aggregation.} Once tokens are finalized,
non-selected tokens are incorporated into retained
representatives using spatial, codec-derived temporal, and feature similarity. Together, these components preserve appearance context,
prioritize temporal updates, and absorb compatible redundancy under a
fixed visual-token budget, without changing the visual encoder or LLM
weights.


We evaluate \method{} on LLaVA-OneVision, LLaVA-Video, InternVL3.5, Qwen3-VL, and Qwen3.5-35B-A3B across VideoMME, MVBench, MotionBench, LongVideoBench, and Charades-TimeLens.
Across the evaluated retention settings, \method{} improves aggregate
accuracy over the compared training-free compression baselines.
Notably, compared to the vanilla LLaVA-OneVision baseline, it achieves higher average accuracy across the four benchmarks while retaining only 15\% of the tokens.

To conclude, our main contributions are as follows:
\begin{itemize}
    \item We introduce \method{}, a training-free framework that uses the video codec reference-update structure to compress vision tokens in Video LLMs.


    \item We develop a role-specific selection strategy that
    couples I-frame semantic anchoring with subsequent update
    evidence while prioritizing complementary P-frame updates
    over repeated semantic context. This coordination preserves
    persistent visual context and reserves limited token capacity
    for fine-grained temporal evidence.

    \item Extensive experiments across five Video LLMs, five benchmarks, and multiple compression budgets demonstrate consistent improvements over SOTA training-free baselines.
\end{itemize}

\section{Related Work}
\subsection{Video Coding and Codec Representations}
Video coding exploits spatial and temporal redundancy to reduce storage
and transmission costs.
Early standards such as H.261 established hybrid block-based coding,
combining motion-compensated prediction with transform
coding~\citep{sullivan2012hevc}.
I-frames encode appearance, whereas P-frames
predict content from previously decoded reference pictures.
Motion vectors specify reference locations, while the remaining prediction errors are encoded as residuals through transform, quantization, and entropy coding.
This prediction-and-correction principle is retained in modern standards
including H.264/AVC, H.265/HEVC, and H.266/VVC, despite increasingly
sophisticated partitioning and prediction
tools~\citep{wiegand2003h264,sullivan2012hevc,bross2021vvc}.
Their bitstreams therefore contain coded appearance, motion, residual,
and reference information that can support Video LLM vision token compression beyond
pixel reconstruction.

\subsection{Visual Token Compression for Video LLMs}
Training-free visual token compression reduces computation by selecting
or aggregating tokens according to importance and redundancy.
Attention-based pruning and attention--feature selection preserve
salient or representative tokens before or inside the
LLM~\citep{chen2024fastv,yang2025visionzip,huang2024prunevid}.
Feature similarity identifies redundant tokens that can share a
representative~\citep{yang2025visionzip}, while diversity-based selection
preserves coverage of distinct visual evidence rather than repeatedly
retaining similar high-scoring tokens~\citep{alvar2025divprune}.
Cross-frame fusion and spatiotemporal merging exploit repeated content
across neighboring frames, with compression extending from the vision
encoder to decoding-time
caches~\citep{wang2026earlytom,tao2024dycoke,fu2025framefusion,hyun2025sttm}.
Temporal segmentation, density-based selection, and
reconstruction-oriented uniqueness further coordinate coverage and
token budgets across a
video~\citep{shen2025fastvid,shao2025holitom,yuan2026unicomp}.
Tree- and forest-based approaches explicitly organize token
correspondences using feature similarity and spatial--temporal
constraints~\citep{ju2026forestprune,fan2026flashvid}.
Despite differences in compression stage and grouping granularity,
these approaches largely infer importance and redundancy from learned
model representations.

However, attention-based importance may overlook whether content has already been sufficiently represented. Under limited budgets, repeatedly salient appearance can crowd out subtle updates, while similarity-based pruning or merging risks suppressing discriminative motion and state changes. \method{} complements these signals with codec reference-update structure, preserving appearance anchors while reserving capacity for informative temporal updates.

\subsection{Codec-Based Video Understanding}
Codec representations have long been exploited for traditional video understanding. 
Early compressed-domain methods treat I-frame appearance,
motion vectors, and residuals as complementary inputs, using
motion-vector networks, multi-stream processing, and learned motion
refinement~\citep{zhang2016motionvector,wu2018coviar,shou2019dmcnet}.
Teacher-student learning and multimodal attention further improve
compressed-domain representations~\citep{battash2020mfcd,chen2022mmvit}.
Codec primitives also support pose estimation, event-boundary detection,
and video object
segmentation~\citep{fan2021motionadaptive,li2022compressedboundary,xu2022compressedvos}.
These task-specific approaches establish the usefulness of codec
information for visual understanding.

Recent codec-aware Video LLMs combine sparse RGB appearance with learned
GOP-level motion features or lightweight motion/residual
representations~\citep{zhao2025ema,sarkar2026cope,yashima2026remora}.
Others redesign the visual interface through codec-aligned sparse
encoders, compact predictive tokens, or codec-native
tokenizers~\citep{tang2026onevisionencoder,hou2026adacodec,yang2026magevl}.
Their common emphasis is constructing or learning visual
representations from codec information through dedicated encoders,
pretraining, or multimodal fine-tuning.
However, \method{} uses codec information to organize and compress existing visual tokens which brings codec-derived temporal cues to pretrained semantic representations without requiring additional model training

\section{Method}
\label{sec:method}

\begin{figure*}[t]
    \centering
    \includegraphics[width=\textwidth]{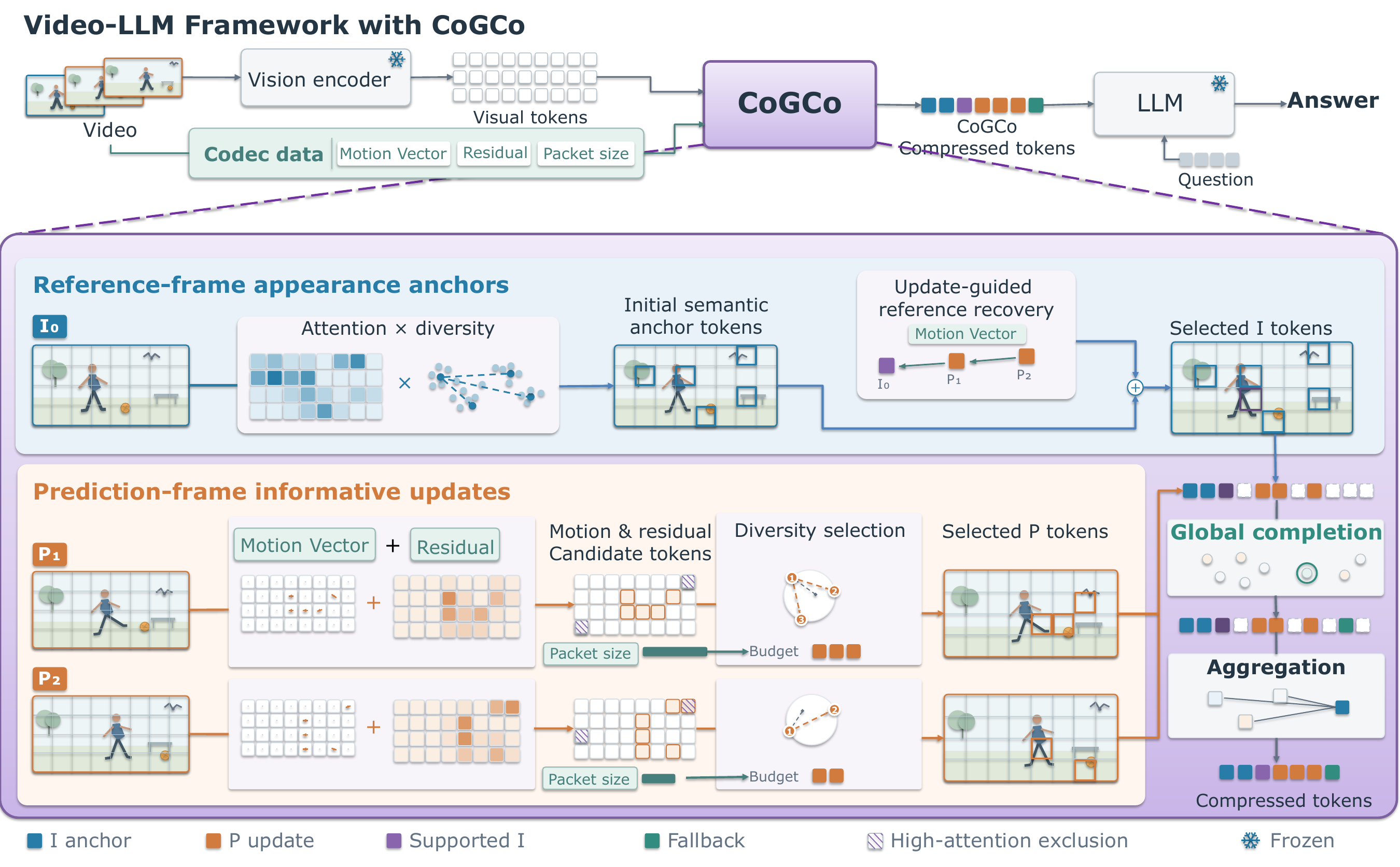}
    \caption{
\textbf{Overview of \method.}
Codec guides visual-token compression before the LLM.
I-frames form attention-guided semantic anchors, while motion and residual cues identify P-frame update candidates; high-attention positions are excluded in P-frames and packet costs guide P-frame budgets.
Later update evidence recovers overlooked reference locations, followed by global completion and compatible feature aggregation.
}
    \label{fig:overview}
\end{figure*}

As illustrated in Figure~\ref{fig:overview}, \method uses codec data to compress
the visual tokens produced by the vision encoder before they enter the LLM. The framework comprises four main components.
\textbf{(1) Codec-guided token selection} establishes semantic anchors on reference frames using attention and feature diversity, while subsequent update evidence helps recover overlooked reference locations. For prediction frames, it selects complementary update tokens based on motion, residuals, and feature diversity, while excluding a small fraction of high-attention positions from selection to focus limited P-frame capacity on
complementary updates.
\textbf{(2) Packet-aware budget allocation} efficiently
coordinates reference and update capacity by reserving
reference tokens and distributing P-frame budgets according
to codec packet costs.
\textbf{(3) Global completion} fills unused capacity with complementary
tokens from across the video, finalizing
the representative set.
\textbf{(4) codec-guided token aggregation}
incorporates compatible non-selected features into the retained
representatives using spatial, codec, and
feature-similarity relationships.

\subsection{Codec-Guided Token Selection}
\label{sec:root_selection}
\label{sec:roles}
To separately capture static visual context and dynamic scene updates, we first preserve reference appearance and predictive changes through role-specific selection. 

\subsubsection{Reference-Frame Appearance Anchors}
\label{sec:ianchors}

\paragraph{Initial semantic anchors.}
Reference appearance supplies context for interpreting later changes,
but repetitive responses can consume its anchor budget. We combine
attention with feature distinctiveness. Given within-frame
rank-and-magnitude calibrated attention $\widetilde a_{t,i}$, and denoting cosine distance between original visual features by $d(\cdot,\cdot)$, the initial I-frame score is
\begin{equation}
    u_{t,i}
    =
    \min_{j\ne i}d\bigl((t,i),(t,j)\bigr),
    \qquad
    J_{t,i}^{I}
    =
    \widetilde a_{t,i}\max(u_{t,i},\varepsilon).
    \label{eq:codec_i_score}
\end{equation}
Here $u_{t,i}$ measures nearest-neighbor feature distinctiveness and $\varepsilon>0$ is a small positive floor. The resulting score initializes attention-calibrated max-min diversity selection: after the first anchor, the diversity term is updated against the currently selected I-frame anchors, favoring tokens that remain both semantically important and feature-distinct from the retained set. Selection continues within the offered I-frame budget to form the initial anchor set $S_t^{I,0}$. 

\paragraph{Update-guided reference recovery.}
Initial anchors capture salient and diverse I-frame appearance,
but may miss reference locations that become important for
interpreting later changes.
We therefore trace P-frame update evidence back to the
corresponding I-frame locations through codec prediction chains.
Supported but unselected I-frame positions form a video-wide
candidate pool, from which we select additional reference tokens
by feature diversity against all retained representatives,
subject to the remaining token budget.
Support computation and selection details are provided in
Appendix~\ref{app:allocation}.

\subsubsection{Prediction-Frame Informative Updates}
\label{sec:pupdates}
Appearance anchors preserve reference context, but do not indicate which information must be newly represented in subsequent frames. We therefore use codec residual and motion evidence to identify locations that contain potential updates in P-frames. Since high-attention visual features tend to capture broad semantic context rather than localized updates, we preserve their role as reference context but restrict a small fraction from becoming independent P-frame representatives. Within the resulting candidate pool, diversity is then used to select complementary update representatives.


\paragraph{Update candidates.}
Let $r_{t,i}$ be the nonnegative, patch-pooled cue from the decoder's
residual buffer. To reduce coherent camera motion, we estimate an affine
field $\widehat{\mathbf m}_t(\mathbf p)$ using low-residual positions.
The compensated motion magnitude and raw update evidence are
\begin{equation}
o_{t,i}
=
\left|
\mathbf m_{t,i}
-
\widehat{\mathbf m}_t(\mathbf p_i)
\right|_2,
\qquad
e_{t,i}=r_{t,i}+o_{t,i}.
\label{eq:codec_update}
\end{equation}

We form the P-frame update candidate pool $\mathcal A_t$ by thresholding
the raw evidence $e_{t,i}$, retaining positions with strong
codec-indicated update evidence. The threshold and candidate-pool
safeguards are detailed in Appendix~\ref{app:calibration}.

\paragraph{Role-specific high attention exclusion.}
Because high attention features primarily carry overall semantic
context rather than local information that requires additional P-frame capacity,
we exclude the top-$\delta$ attention fraction of each
P-frame from independent update selection, denoting these positions
by $\mathcal E_t$. The resulting eligible update pool is
$\mathcal C_t=\{i\in\mathcal A_t \mid i\notin\mathcal E_t\}$.
This restriction prevents these positions from becoming independent
P-frame representatives, including during global completion, while
their features remain available for compatible aggregation.
The diagnostic analysis, sensitivity experiments on $\delta$, and implementation details are provided in Appendix~\ref{app:hyperparameters}.


\paragraph{Within-frame diversity selection.}
Within each P-frame, we order the eligible update candidates by
greedy max-min feature diversity. The first candidate is initialized
as the one with the greatest mean cosine distance to the others, and
each subsequent candidate maximizes its minimum distance to the
already selected candidates:
\begin{equation}
    i_1=
    \arg\max_{i\in\mathcal C_t}
    \frac{
    \sum_{j\in\mathcal C_t\setminus\{i\}}d_t(i,j)
    }{
    |\mathcal C_t|-1
    },
    \qquad
    i_{\ell+1}=
    \arg\max_{i\in\mathcal C_t\setminus\mathcal S_t^{P,\ell}}
    \min_{j\in\mathcal S_t^{P,\ell}}d_t(i,j),
    \label{eq:codec_p_diversity}
\end{equation}
where $d_t(i,j)=d((t,i),(t,j))$ and
$\mathcal S_t^{P,\ell}$ contains the first $\ell$ candidates in this
ordering. The number of retained candidates is determined by the
GOP-aware allocation described in Section~\ref{sec:budget}.

\subsection{Packet-aware budget allocation}
\label{sec:budget}
Role-specific selection determines which visual evidence should be
retained within each frame, but not how the fixed token budget should
be distributed across the video. We therefore allocate capacity
hierarchically: first across prediction groups while preserving
reference capacity, and then among P-frames using codec packet costs
to reflect their relative update demand. 

We first distribute the total budget across prediction groups
in proportion to their original visual-token counts, giving each
group a budget $B_g$ with $\sum_g B_g=B$.
Within each group, the I-frame is first assigned an anchor budget,
while the remaining capacity is shared by its P-frames.
Let $A_g$ denote the number of accepted I-frame anchors and $n_g^P$ the number
of P-frames. We cap the total P-frame budget as
\begin{equation}
    C_g^P
    =
    \min\left\{
    B_g-A_g,\,
    \left\lfloor
    \frac{n_g^P B_g}{n_g^P+\alpha_{\min}}
    \right\rfloor
    \right\},
    \label{eq:codec_p_cap}
\end{equation}
where $\alpha_{\min}$ reserves sufficient capacity for reference
content.

We further use the codec packet cost as a lightweight cue for relative update demand, as higher coding cost generally indicates a larger amount of frame-specific update information. However, allocating the budget solely according to packet cost could under-represent low-cost frames that still contain useful visual evidence. We therefore combine uniform coverage with packet-adaptive
allocation. For $t\in\mathcal P_g$, we define
\begin{equation}
    w_t
    =
    (1-\lambda)
    +
    \lambda
    \frac{\hat q_t}{\overline{\hat q}_{\mathcal P_g}},
    \label{eq:codec_packet_allocation}
\end{equation}
where $\hat q_t=\log(1+q_t/m_g)$ is the median-normalized packet cost,
$m_g=\max\{\operatorname{median}_{u\in\mathcal P_g}q_u,1\}$, and
$\overline{\hat q}_{\mathcal P_g}$ is its group mean.
Following prior allocation schemes that balance uniform coverage with adaptive demand~\citep{hu2012ratecontrol,feng2025adakv,wu2023adaptive}, we use $\lambda=0.5$, yielding an equal mixture of uniform and codec-adaptive frame allocation. Allocation details are provided in Appendix~\ref{app:allocation}.

\subsection{Global Completion and Codec-Guided Token Aggregation}
\label{sec:aggregation}
\paragraph{Global completion.}
Any capacity left after local I/P selection and
Update-guided reference recovery is released to a video-global
pool, where remaining eligible I/P positions compete against each other by unweighted max-min diversity. This allows unused local capacity
to be reassigned to complementary evidence elsewhere in the video.

\paragraph{Codec-Guided Token Aggregation.}
Selecting tokens still leaves compatible evidence in non-selected tokens.
We incorporate that evidence through feature-checked assignments,
rather than discarding every non-selected token or treating every codec link as
a valid semantic merge.

We first preserve all pre-recorded assignments whose destinations are retained tokens. Remaining unassigned I-frame positions and active P-frame positions are then matched to compatible retained tokens within the same frame. For P-frame tokens outside the candidate pool, assignments may instead be routed through codec parent links to a retained ancestor when the destination feature similarity satisfies the corresponding criterion. To ensure coverage, a final pass first attempts assignment to a retained ancestor and searches all retained tokens throughout the video. Each discarded token is assigned to at most one retained token, and all evaluations are performed using the original token features. Route-specific assignment criteria are detailed in Appendix~\ref{app:merge}.

Following previous token-merging
practice, a token $w$ with accepted members $\mathcal M_w$ becomes
\begin{equation}
    \overline{\mathbf x}_w
    =
    \frac{
    \mathbf x_w+
    \sum_{v\in\mathcal M_w}\omega_{vw}\mathbf x_v
    }{
    1+\sum_{v\in\mathcal M_w}\omega_{vw}
    }.
    \label{eq:codec_merge}
\end{equation}
Unmatched features are pruned and the resulting $B$ aggregated tokens retain their
representative positions and original sequence order and are passed
to the frozen LLM.

\subsection{Spatiotemporal Encoder Adaptation}
\label{sec:spatiotemporal}
\label{sec:qwenmethod}

Spatiotemporal encoders, including Qwen3-VL and
GLM-4.1V-Thinking, jointly encode multiple
frames~\citep{bai2025qwen3vl,glm2025thinking}, whereas codec roles
remain frame-specific. For temporal group size
$k$, source position $(t,i)$ maps to native position
$\phi(t,i)=(\lfloor t/k\rfloor,i)$, using zero-based indices.
Our evaluated Qwen3-VL adapter uses $k=2$.
Codec evidence, candidate provenance, and prediction chains
are constructed on the source timeline before projection.

Each source frame retains its I/P role and Group of Pictures (GOP) membership,
including within mixed IP and PI units. It contributes
$1/k$ native-grid capacity to budget bookkeeping, while
retention counts unique native positions. Source GOPs are
processed chronologically: their I-frame roles establish
reference anchors, followed by selection for their source
P-frames. Predictive allocation uses individual source-frame
packet costs, and local selection uses the corresponding
source-specific candidates and codec scores.

All selection calls share the set of previously retained
physical representatives, including those selected by earlier
P-frame roles. These representatives seed subsequent selection
and cannot consume another slot. Remaining capacity is handled
by update-guided reference recovery and global completion
in the native feature domain. Role-dependent eligibility and
model integration are detailed in Appendix~\ref{app:qwen}.

\section{Experiments}
\subsection{Experimental Setup}
\label{sec:setup}

\paragraph{Implementation.}
We re-encode the videos using an H.264 I/P prediction structure with no B-frames. The resulting codec sidecar records the frame type and reference index for each frame, together with motion vectors and residuals for predictive regions. We then map these block-level codec signals to the corresponding visual-token grid using the original image resolution and backbone-specific token layout. 

We evaluate LLaVA-OneVision-7B, LLaVA-Video-7B, InternVL3.5-8B, Qwen3-VL-8B, and the larger Mixture-of-Experts (MoE) model Qwen3.5-35B-A3B~\citep{li2024llavaonevision,zhang2024llavavideo,wang2025internvl35,bai2025qwen3vl,qwen3.5}. LLaVA-OneVision, InternVL, and the Qwen models use 32 source frames on the three general benchmarks; LLaVA-Video uses 64 frames following the previous standard. All use eight frames on MotionBench.
All models are frozen, and experiments run on a cluster equipped with 16 NVIDIA V100 GPUs. Complete implementation details and parameter configurations are provided in Appendix~\ref{app:implementation}.

\paragraph{Comparisons and benchmarks.}
We evaluate on VideoMME~\cite{fu2024videomme}, MVBench~\cite{li2023mvbench}, MotionBench~\cite{hong2025motionbench}, LongVideoBench~\cite{wu2024longvideobench}, and Charades-TimeLens~\cite{zhang2026timelens} covering general video understanding, temporal and motion reasoning, long-video understanding and fine-grained temporal grounding at 15\%, 20\%, and 25\% visual-token retention ratios. We compare all methods under same protocol across VisionZip~\citep{yang2025visionzip}, FastVID~\citep{shen2025fastvid}, UniComp~\citep{yuan2026unicomp}, and FlashVID~\citep{fan2026flashvid} methods. Additional experiments are provided in Appendix~\ref{app:additional_exp}.

\begin{table*}[t]
\centering
\small
\setlength{\tabcolsep}{2.7pt}
\renewcommand{\arraystretch}{0.94}
\caption{
Comparison of SOTA training-free token compression methods across framewise Video LLMs.}
\label{tab:main}
\resizebox{\textwidth}{!}{%
\begin{tabular}{lcccccccccc}
\toprule
\multirow{2}{*}{Method}
& \multirow{2}{*}{Ret.}
& \multicolumn{4}{c}{VideoMME}
& \multirow{2}{*}{MVBench}
& \multirow{2}{*}{MotionBench}
& \multirow{2}{*}{LongVideoBench}
& \multirow{2}{*}{Avg.}
& \multirow{2}{*}{Rel. Acc.} \\
\cmidrule(lr){3-6}
& & Short & Medium & Long & Overall
& & & & & \\
\midrule

\rowcolor{gray!15}
\multicolumn{11}{c}{\textbf{LLaVA-OneVision}} \\

Vanilla & 100\%
& 69.9 & 56.7 & 48.9 & 58.5
& 58.3 & 53.2 & 56.6
& 56.7 & 100.0\% \\

\cmidrule(lr){1-11}

VisionZip & 25\%
& 68.8 & 57.3 & 48.2 & 58.1
& 57.8 & 51.5 & 56.4
& 56.0 & 98.8\% \\


FastVID & 25\%
& 69.9 & 56.3 & 47.4 & 57.9
& \textbf{58.1} & 51.6 & 55.9
& 55.9 & 98.6\% \\

UniComp & 25\%
& 70.9 & 57.1 & 48.4 & 58.8
& 56.8 & 52.4 & 57.6
& 56.4 & 99.6\% \\

FlashVID & 25\%
& 71.2 & 57.0 & 49.3 & 59.2
& 58.0 & 53.1 & 56.3
& 56.7 & 100.0\% \\

\method (ours) & 25\%
& \textbf{71.3} & \textbf{57.3} & \textbf{49.8} & \textbf{59.5}
& 58.0 & \textbf{53.5} & \textbf{57.9}
& \textbf{57.2} & \textbf{101.0\%} \\

\cmidrule(lr){1-11}

VisionZip & 20\%
& 68.6 & \textbf{57.0} & 48.3 & 58.0
& 57.6 & 51.5 & 55.4
& 55.6 & 98.2\% \\


FastVID & 20\%
& 69.9 & 56.3 & 47.4 & 57.9
& 58.1 & 51.4 & 55.9
& 55.8 & 98.5\% \\

UniComp & 20\%
& \textbf{70.6} & 56.9 & 48.2 & 58.6
& 56.6 & 51.6 & 57.7
& 56.1 & 99.1\% \\

FlashVID & 20\%
& 70.1 & 55.4 & 48.9 & 58.2
& 58.2 & 52.7 & 57.4
& 56.6 & 100.0\% \\

\method (ours) & 20\%
& 70.0 & 56.8 & \textbf{49.8} & \textbf{58.8}
& \textbf{58.2} & \textbf{53.7} & \textbf{58.0}
& \textbf{57.2} & \textbf{100.9\%} \\

\cmidrule(lr){1-11}

VisionZip & 15\%
& 63.8 & 54.6 & 48.3 & 55.6
& 53.5 & 50.0 & 54.1
& 53.3 & 94.1\% \\


FastVID & 15\%
& 69.7 & 55.8 & 47.7 & 57.7
& \textbf{58.2} & 51.0 & 56.7
& 55.9 & 98.7\% \\

UniComp & 15\%
& 69.6 & 55.5 & 48.5 & 57.9
& 55.9& 51.3 & 57.4
& 55.6 & 98.2\% \\

FlashVID & 15\%
& 69.6 & 56.0 & 48.9 & 58.2
& 57.9 & 52.4 & 57.3
& 56.5 & 99.6\% \\

\method (ours) & 15\%
& \textbf{69.8} & \textbf{56.9} & \textbf{49.9} & \textbf{58.9}
& 57.7 & \textbf{53.2} & \textbf{58.1}
& \textbf{57.0} & \textbf{100.6\%} \\

\midrule

\rowcolor{gray!15}
\multicolumn{11}{c}{\textbf{LLaVA-Video}} \\

Vanilla & 100\%
& 77.0 & 62.1 & 53.3 & 64.2
& 61.9 & 53.6 & 59.5
& 59.8 & 100.0\% \\

\cmidrule(lr){1-11}

VisionZip & 25\%
& 74.0 & 60.3 & 52.9 & 62.4
& 60.0 & 50.1 & 58.3
& 57.7 & 96.5\% \\

FastVID & 25\%
& 74.7 & 60.1 & 53.6 & 62.8
& \textbf{60.5} & 52.1 & 58.2
& 58.4 & 97.7\% \\

UniComp & 25\%
& 70.3 & 58.4 & 52.3 & 60.4
& 59.0 & 52.2 & \textbf{59.4}
& 57.8 & 96.6\% \\

FlashVID & 25\%
& 74.2 & \textbf{61.4} & 51.6 & 62.4
& 60.2 & 52.8 & 58.4
& 58.5 & 97.7\% \\

\method (ours) & 25\%
& \textbf{74.7} & 60.3 & \textbf{54.1} & \textbf{63.1}
& 60.2 & \textbf{52.9} & 59.3
& \textbf{58.9} & \textbf{98.5\%} \\

\cmidrule(lr){1-11}

VisionZip & 20\%
& 72.3 & 59.6 & \textbf{53.3} & 61.7
& 59.8 & 49.4 & 58.0
& 57.2 & 95.7\% \\

FastVID & 20\%
& 74.6 & \textbf{60.8} & 52.3 & \textbf{62.6}
& \textbf{60.2} & 51.8 & 57.1
& 57.9 & 96.9\% \\

UniComp & 20\%
& 69.9 & 58.3 & 52.4 & 60.2
& 58.2 & 51.6 & 59.3
& 57.3 & 95.9\% \\

FlashVID & 20\%
& 74.1 & 60.0 & 52.3 & 62.2
& 59.8 & 52.8 & 58.5
& 58.3 & 97.5\% \\

\method (ours) & 20\%
& \textbf{74.6} & 59.4 & 53.1 & 62.3
& 60.0 & \textbf{53.0} & \textbf{59.3}
& \textbf{58.7} & \textbf{98.1\%} \\

\cmidrule(lr){1-11}

VisionZip & 15\%
& 72.9 & 58.1 & 51.9 & 61.0
& 59.6 & 48.6 & 57.2
& 56.6 & 94.6\% \\

FastVID & 15\%
& 73.4 & 58.1 & 51.8 & 61.1
& 60.3 & 51.4 & 57.7
& 57.6 & 96.4\% \\

UniComp & 15\%
& 70.2 & 57.9 & 51.4 & 59.9
& 56.7 & 51.8 & 58.7
& 56.8 & 94.9\% \\

FlashVID & 15\%
& 73.8 & 59.6 & 52.1 & 61.8
& \textbf{60.4} & 52.5 & 58.3
& 58.3 & 97.4\% \\

\method (ours) & 15\%
& \textbf{74.1} & \textbf{60.0} & \textbf{52.7} & \textbf{62.3}
& 59.5 & \textbf{53.0} & \textbf{58.9}
& \textbf{58.4} & \textbf{97.7\%} \\

\midrule

\rowcolor{gray!15}
\multicolumn{11}{c}{\textbf{InternVL-3.5}} \\

Vanilla & 100\%
& 76.6 & 63.1 & 53.7 & 64.4
& 72.9 & 56.9 & 60.0
& 63.6 & 100.0\% \\

\cmidrule(lr){1-11}
UniComp & 25\%
& 73.9 & 61.4 & 52.2 & 62.5
& 66.8 & 55.4 & 57.7
& 60.6 & 95.4\% \\

FlashVID & 25\%
& 72.0 & 58.8 & 50.8 & 60.5
& 66.7 & 55.5 & 59.2
& 60.5 & 95.2\% \\

\method (ours) & 25\%
& \textbf{74.9} & \textbf{61.6} & \textbf{53.2} & \textbf{63.2}
& \textbf{68.6} & \textbf{55.7} & \textbf{59.8}
& \textbf{61.8} & \textbf{97.3\%} \\

\cmidrule(lr){1-11}
UniComp & 20\%
& 73.1 & 59.7 & \textbf{52.7} & 61.8
& 65.3 & 55.1 & 58.2
& 60.1 & 94.6\% \\

FlashVID & 20\%
& 70.8 & 58.3 & 51.6 & 60.2
& 65.1 & 55.0 & 57.6
& 59.5 & 93.6\% \\

\method (ours) & 20\%
& \textbf{74.6} & \textbf{59.7} & 51.7 & \textbf{62.0}
& \textbf{67.8} & \textbf{55.5} & \textbf{59.2}
& \textbf{61.1} & \textbf{96.2\%} \\

\cmidrule(lr){1-11}
UniComp & 15\%
& 70.4 & 58.2 & 52.2 & 60.3
& 63.4 & 54.9 & \textbf{57.8}
& 59.1 & 93.0\% \\

FlashVID & 15\%
& 70.4 & 58.8 & 51.2 & 60.1
& 64.7 & 55.3 & 57.6
& 59.4 & 93.5\% \\

\method (ours) & 15\%
& \textbf{72.7} & \textbf{61.1} & \textbf{52.4} & \textbf{62.1}
& \textbf{65.8} & \textbf{55.6} & 57.7
& \textbf{60.3} & \textbf{94.9\%} \\

\bottomrule
\end{tabular}
}
\end{table*}

\subsection{Results}
\label{sec:mainresults}
\paragraph{Accuracy across backbones and budgets.}
Tables~\ref{tab:main} ,~\ref{tab:qwen}{, and~\ref{tab:moe_results}} show that \method attains the highest four-benchmark average among the compared methods in all backbone-budget combinations. LLaVA-OneVision preserves over 100\% of its uncompressed average performance at the 15\% retention ratio. And LLaVA-Video preserves 98\% of its average performance at a retention ratio as low as 15\%. Even with InternVL, we preserve 96\% of the uncompressed performance on average across the three retention settings, improving relative accuracy over FlashVID by 2.0 percentage points on average. Furthermore, this advantage scales effectively to the larger MoE backbone Qwen3.5-35B-A3B (Table~\ref{tab:moe_results}), where \method achieves the best average accuracy across all budgets and widens its average margin over FlashVID as the token budget tightens.



\paragraph{Fine-grained temporal and long-video reasoning.}
\method shows strong resilience on benchmarks requiring fine-grained motion cues, long-range context, and precise temporal boundaries. On MotionBench and LongVideoBench, \method consistently outperforms the compared compression baselines across retention settings, maintaining a +0.8 percentage point gain on both benchmarks for LLaVA-OneVision even at the tightest 15\% budget. Beyond multi-choice VideoQA, Table~\ref{tab:charades_grounding} shows that on Charades-TimeLens temporal grounding with Qwen3-VL, \method surpasses FlashVID and UniComp across mIoU, R@0.3, R@0.5, and R@0.7, retaining 98.0\% of full-token mIoU at 25\% retention and widening its lead over FlashVID at 15\%. This confirms that codec-guided P-frame update selection preserves discriminative action transitions rather than smoothing out temporal boundaries.

\paragraph{Compression-accuracy trade-off.}
Figure~\ref{fig:ov_tradeoff} plots the equal-weight four-benchmark average
against target visual-token retention on LLaVA-OneVision.
\method achieves the highest average at every evaluated setting.
Reducing target retention from 25\% to 15\% lowers average accuracy by
only 0.2 percentage points, from 57.2\% to 57.0\%.
At 15\% retention, \method still outperforms both the full-token baseline (56.7\%) and FlashVID at 25\%. Notably, it achieves this higher accuracy with a 40\% smaller target token budget and 17.0\% lower latency than FlashVID (Figure~\ref{fig:ov_latency}).

\begin{table}[!ht]
\centering
\caption{Comparison of SOTA training-free visual token compression methods on Qwen3-VL-8B backbone.}
\label{tab:qwen}
\small\setlength{\tabcolsep}{7pt}
\begin{tabular}{lcccccc}
\toprule
Method
& Retention
& VideoMME
& MVBench
& MotionBench
& LongVideoBench
& Average\\
\midrule


Vanilla & 100\%
& 61.3
& 66.9
& 55.7
& 58.8
& 60.7\\

\cmidrule(lr){1-7}

UniComp & 25\%
& 57.3
& 63.5
& 52.2
& 53.0
& 56.5 \\

FlashVID & 25\%
& 58.4
& 64.5
& 54.1
& \textbf{57.4}
& 58.6 \\

\method & 25\% & \textbf{59.4} & \textbf{65.3} & \textbf{54.2} & 56.9 & \textbf{59.0} \\

\cmidrule(lr){1-7}

UniComp & 20\%
& 56.4
& 62.6
& 51.6
& 52.4
& 55.8\\

FlashVID & 20\%
& 58.0
& 64.6
& 53.7
& 55.8
& 58.0 \\

\method & 20\% & \textbf{58.4} & \textbf{64.6} & \textbf{53.7} & \textbf{56.7} & \textbf{58.4} \\

\cmidrule(lr){1-7}

UniComp & 15\%
& 54.9
& 59.2
& 50.1
& 50.6
& 53.7\\

FlashVID & 15\%
& 56.4
& \textbf{63.8}
& 52.6
& 54.0
& 56.7\\

\method & 15\% & \textbf{58.1} & 63.4 & \textbf{53.3} & \textbf{56.6} & \textbf{57.9} \\

\bottomrule
\end{tabular}
\end{table}

\begin{table*}[h]
\centering
\caption{Comparison of SOTA training-free visual token compression methods on the larger MoE backbone Qwen3.5-35B-A3B.} 
\label{tab:moe_results}
\small
\begin{tabular}{lcccccc}
\toprule
Method & Retention & VideoMME & MVBench & MotionBench & LongVideoBench & Average \\
\midrule
Vanilla & 100\%
& 66.4
& 72.3
& 62.7
& 62.9
& 66.1\\

\cmidrule(lr){1-7}
UniComp & 25\% & 63.9 & \textbf{69.8} & \textbf{60.2} & 59.6 & 63.4 \\
FlashVID & 25\%& 64.5 & 69.2 & 59.5 & 59.6 & 63.2 \\
CoGCo & 25\% & \textbf{64.6} & 69.3 & 59.8 & \textbf{61.0} & \textbf{63.7} \\
\midrule
UniComp& 20\% & 62.4 & \textbf{69.0} & \textbf{60.0} & 58.4 & 62.5 \\
FlashVID& 20\% & 63.5 & \textbf{69.0} & 59.5 & 58.0 & 62.5 \\
CoGCo& 20\% & \textbf{64.5} & 68.2 & 59.5 & \textbf{60.2} & \textbf{63.1} \\
\midrule
UniComp & 15\% & 61.2 & 67.2 & \textbf{59.5} & 56.6 & 61.1 \\
FlashVID & 15\%& 63.1 & 66.9 & 58.8 & 57.3 & 61.5 \\
CoGCo & 15\%& \textbf{63.5} & \textbf{67.8} & 59.3 & \textbf{59.6} & \textbf{62.6} \\
\bottomrule
\end{tabular}
\end{table*}




















\begin{table*}[!t]
\centering
\begin{minipage}[t]{0.65\textwidth}
\centering
\vspace{0pt}
\captionsetup{type=table}

\caption{Temporal grounding comparison on Charades-TimeLens with Qwen3-VL-8B.}
\label{tab:charades_grounding}

\small
\setlength{\tabcolsep}{9.5pt}
\renewcommand{\arraystretch}{0.9}

\resizebox{\linewidth}{!}{%
\begin{tabular}{lccccc}
\toprule
Model & Retention & mIoU & R@0.3 & R@0.5 & R@0.7 \\
\midrule
Vanilla & 100\% & 47.73 & 68.60 & 52.42 & 26.85 \\
\midrule
UniComp & 25\% & 42.28 & 60.96 & 45.08 & 22.78 \\
FlashVID & 25\% & 46.14 & 65.69 & 49.99 & 26.32 \\
CoGCo &25\% & \textbf{46.78} & \textbf{66.96} & \textbf{51.50} & \textbf{26.73}  \\
\midrule
UniComp & 20\% & 40.67 & 58.46 & 42.85 & 22.00 \\
FlashVID& 20\% & 45.46 & 65.69 & 48.71 & 24.89 \\
CoGCo & 20\% & \textbf{46.05} & \textbf{66.07} & \textbf{50.10} & \textbf{26.32} \\
\midrule
UniComp & 15\% & 38.23 & 55.55 & 39.91 & 20.10 \\
FlashVID &15\% & 44.61 & 64.59 & 47.75 & 24.32 \\
CoGCo &15\% & \textbf{45.44} & \textbf{65.45} & \textbf{49.84} & \textbf{25.99}  \\
\bottomrule
\end{tabular}%
}
\end{minipage}%
\hfill
\begin{minipage}[t]{0.31\textwidth}
\centering
\vspace{0pt}
\includegraphics[width=\linewidth]{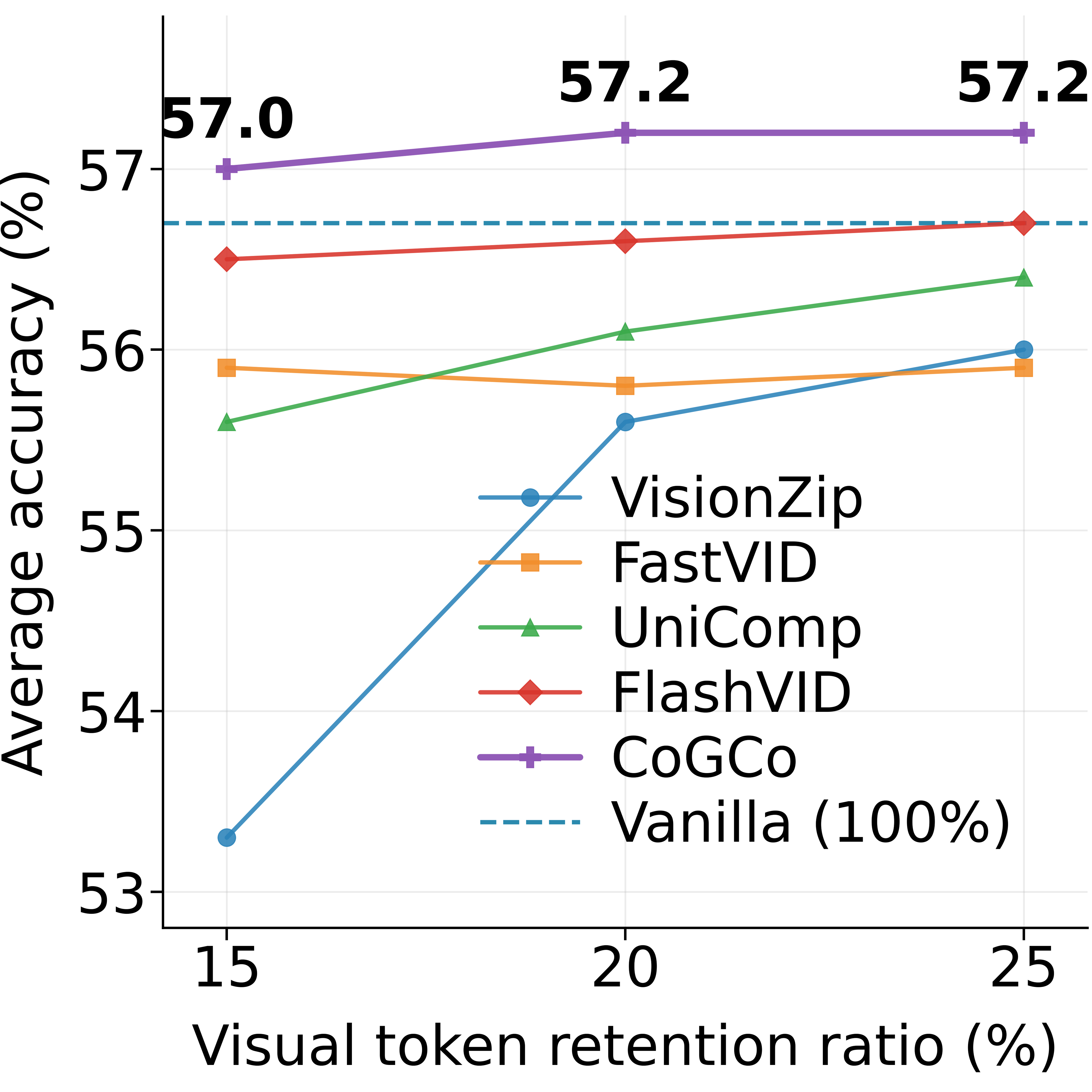}
\captionsetup{type=figure}
\caption{Accuracy-retention trade-off on LLaVA-OneVision.}
\label{fig:ov_tradeoff}
\end{minipage}


\end{table*}

\subsection{Ablation Studies}
\label{sec:ablation}

We ablate two aspects of \method: codec-guided update coordination and
role-specific handling of high attention features.
Table~\ref{tab:abaltion} reports the average accuracy over VideoMME, MVBench, MotionBench, and LongVideoBench on LLaVA-Video at three retention ratios.

\paragraph{Codec-guided update coordination.}
We first examine how codec information contributes to P-frame update
selection and cross-frame coordination.
Replacing within-frame diversity within the codec-defined update pool
with attention-based selection reduces the average from 58.7 to 58.3.
Removing the update candidate pool altogether and applying diversity
directly to P-frame selection causes the largest drop, reaching 57.5
at 15\% retention compared with 58.4 for the full method.
Packet-aware allocation and update-guided reference recovery are
also beneficial: replacing the former with uniform P-frame allocation
or removing the latter reduces the overall average to 58.3.
Together, these results show that codec cues are useful not only for
identifying candidate updates, but also for distributing update
capacity and refining reference coverage.

\paragraph{Role-specific high attention handling.}
We next examine whether high attention tokens should be treated
differently according to their reference or update role.
Removing P-frame attention exclusion reduces the overall average from
58.7 to 58.4, while applying the same exclusion to both I- and P-frames
also yields 58.4.
Randomly excluding the same number of P-frame positions still performs worse than the full method.
These results indicate that the gain does not arise simply from removing
P-frame tokens: preserving high attention features as potential
reference context while restricting their independent P-frame selection
provides a better use of the limited update budget.

\begin{table*}[t]
\centering
\begin{minipage}[t]{0.65\textwidth}
\centering
\vspace{0pt}
\captionsetup{type=table}
\caption{Ablations on LLaVA-Video. Each entry averages VideoMME, MVBench, MotionBench, and LongVideoBench. }
\label{tab:abaltion}

\small
\setlength{\tabcolsep}{2.7pt}
\renewcommand{\arraystretch}{0.94}

\resizebox{\linewidth}{!}{%
\begin{tabular}{lccccc}
\toprule
Variant & 25\% Ret. & 20\% Ret. & 15\% Ret. & Average \\
\midrule
\multicolumn{5}{l}{\textit{Codec-guided coordination}} \\
Attn-based P candidates selection & 58.7 & 58.2 & 58.1 & 58.3 \\
Without update-guided P candidates& 58.5 & 57.8 & 57.5 & 57.9 \\
Uniform P-frame allocation& 58.5 & 58.5 & 58.0 &  58.3\\
No update-guided reference recovery& 58.4 & 58.3 & 58.2 & 58.3 \\

\midrule
\multicolumn{5}{l}{\textit{Role-aware attention handling}} \\
No attention-based exclusion& 58.6 & 58.6 & 57.9 & 58.4\\
Exclude in both I and P frames& 58.7 & 58.7 & 57.9 & 58.4 \\
Random P exclusion, equal count& 58.8 & 58.6 & 58.2 & 58.5 \\
\midrule
Full \method & 58.9 & 58.7 & 58.4 & 58.7 \\
\bottomrule
\end{tabular}
}
\end{minipage}
\hfill
\begin{minipage}[t]{0.31\textwidth}
\centering
\vspace{0pt}
\includegraphics[width=\linewidth]{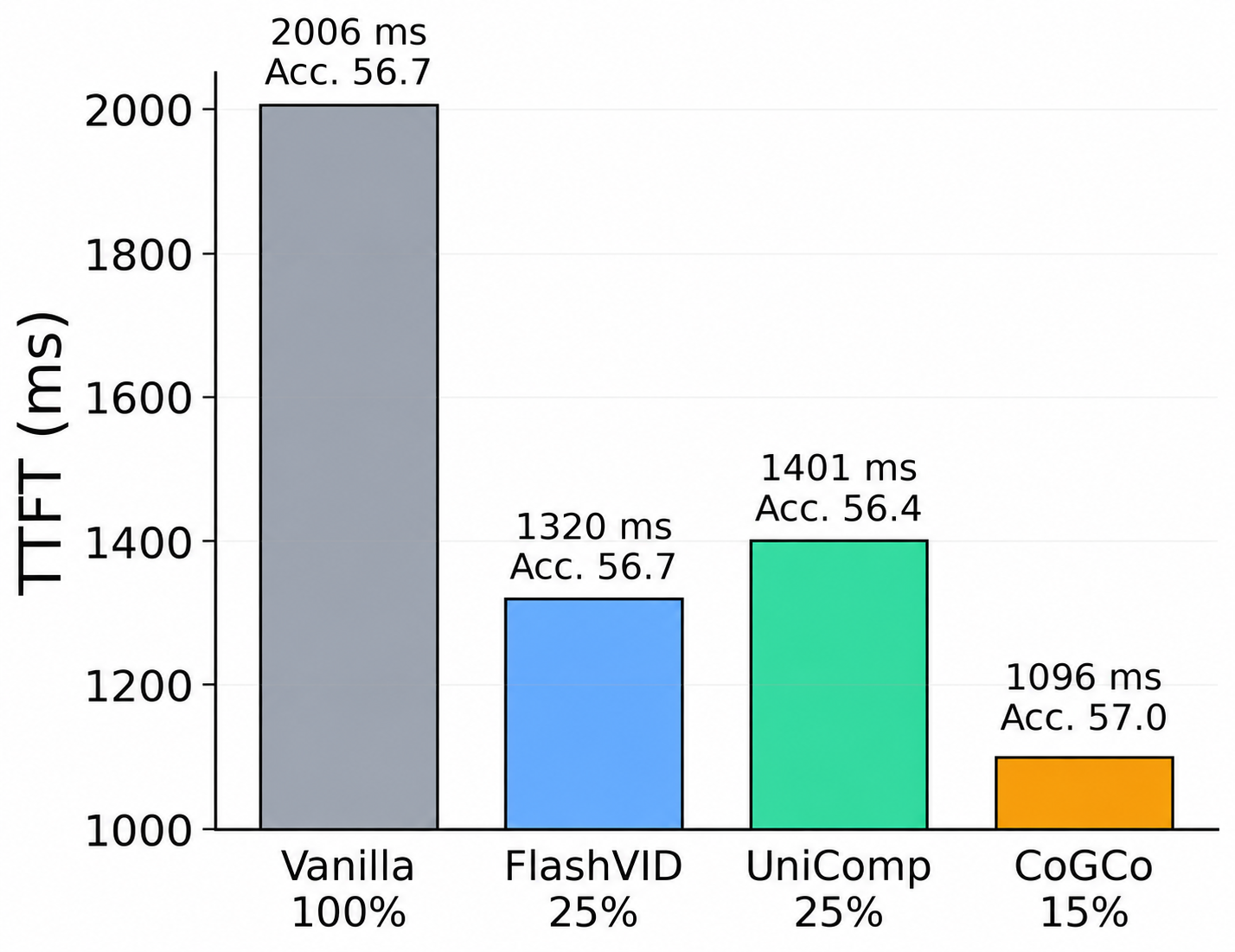}
\captionsetup{type=figure}
\vspace{-5mm}
\caption{Time-To-First-Token (TTFT) comparison at comparable accuracy on LLaVA-OneVision.}
\label{fig:ov_latency}
\end{minipage}

\end{table*}

\section{Conclusion}

We presented \method{}, a training-free video token compression
framework that uses video codecs
as a natural prior for preserving semantic context and temporal
evidence. Attention- and diversity-aware selection establishes
I-frame semantic anchors, while subsequent predictive evidence
helps recover initially overlooked reference content. P-frame
selection complements these anchors with diverse updates identified
through motion and residual cues, restricting independent selection
from high-attention fraction to reserve capacity for
fine-grained temporal evidence. Codec-guided allocation and
aggregation coordinate these complementary representations under
a limited token budget without modifying model weights.
Across five Video LLM backbones and five benchmarks, \method{} improves aggregate accuracy over the compared training-free compression baselines at the evaluated retention settings.
On LLaVA-OneVision, its four-benchmark average exceeds the
uncompressed vanilla version at only 15\% retention.
Limitation and discussion are provided in Appendix~\ref{sec:limitations}.

\section*{AI Use Disclosure}

Generative AI tools were used to assist with language editing and polishing, including improving grammar, clarity, readability, and presentation. Generative AI tools were also used to create and edit software code. The tools were not used to develop the research methodology, design experiments, generate or interpret experimental results, or formulate the scientific conclusions of this work. All AI-assisted edits were reviewed and verified by the authors. The authors take full responsibility for the final content of the paper.

\newpage

\bibliography{iclr2027_conference}
\bibliographystyle{iclr2027_conference}

\newpage

\appendix
\section{Implementation and Evaluation Protocol}
\label{app:implementation}

\subsection{Data Preparation and Evaluation Setup}
\label{app:alignment}

\paragraph{Frame sampling and codec preparation.}
The preparation pipeline fixes the sampled frame sequence and
spatial transformation before extracting codec metadata.
Visual inputs and codec signals therefore refer to the same
prepared sequence.
LLaVA-OneVision, InternVL3.5, and Qwen models use 32 source frames on VideoMME, MVBench, and LongVideoBench, while LLaVA-Video uses 64 frames. All five backbones use eight frames on MotionBench.

The prepared videos use an H.264 I/P prediction structure with
a single reference and no B-frames.
Scene-cut I-frames are allowed, so the sampled sequence need
not consist of one I-frame followed by a fixed number of
P-frames.
The codec sidecar records frame types, reference indices,
motion vectors, patch-level residual cues, and frame packet
sizes.

\paragraph{Spatial and temporal alignment.}
Patch centers and motion displacements are interpreted in
the recorded image coordinate system.
The displaced position is quantized by floor and clipped at
the image boundary when constructing codec parent links.
Invalid reference indices use the guarded previous-frame
fallback.
I-frame motion and residual maps are zeroed, and negative
residual values are clipped.

The evaluated framewise implementation uses the cached,
nonnegative, patch-pooled cue from the decoder's residual
buffer.
Qwen3-VL instead requires an explicit source-frame-to-temporal-unit
mapping, detailed in Appendix~\ref{app:qwen}.

\paragraph{Packet metadata and preprocessing cost.}
Frame packet sizes are read from companion metadata associated
with the prepared video.
The loader checks frame counts, the I/P timeline, and the
association between the packet metadata and codec sidecar.
Packet sizes must be finite and positive.
They represent coding costs, rather than semantic annotations
or visual-token counts.

Codec metadata is prepared in advance and reused across
questions about the same video.
The outer selector does not re-encode the video or invoke
packet probing for each question.
Sidecar preparation is a one-time per-video preprocessing cost
and is excluded from the model-inference TTFT reported in
Figure~4; the timing boundary is specified in
Appendix~\ref{app:latency}.

\subsection{Backbone Interfaces and Token Accounting}
\label{app:budget}

\paragraph{Visual interfaces.}
Table~\ref{tab:interfaces} summarizes the visual grids and
inner-pruning schedules.
LLaVA-OneVision uses bilinear spatial pooling, whereas
LLaVA-Video uses average pooling.
InternVL3.5 uses one tile per frame, pixel-shuffle/projector
features, and its model-specific conversational wrapper.
These three framewise backbones share the same outer
selection and aggregation algorithm.

Qwen3-VL uses native temporal patches spanning two source
frames.
Its source-frame bookkeeping, physical-token mapping, and
adapter-specific selection rules are described separately
in Appendix~\ref{app:qwen}.
Newline, separator, timestamp, and other formatting positions
are handled by the corresponding model interface rather than
treated as independent codec patch tokens.

\paragraph{Compression configuration.}
We adopt FlashVID's hybrid compression convention, combining
expanded pre-LLM token retention with a fixed inner-LLM pruning
step~\citep{fan2026flashvid}.
The reported retention setting $r$ specifies the nominal
compression budget rather than a uniform token fraction at
every LLM layer.
The outer expansion factor and backbone-specific inner-pruning
schedules are fixed across datasets and retention settings;
they are not tuned as part of CoGCo.
For a nominal retention setting $r\in\{0.15,0.20,0.25\}$,
the outer token budget is
\begin{equation}
\rho_v=\min(1,er),
\qquad
B=\max\!\left\{
1,\min\!\left(V,\left\lfloor V\rho_v\right\rfloor\right)
\right\},
\label{eq:budget}
\end{equation}
where $V$ is the number of physical visual patch tokens
and $e=1.25$ is the outer-budget scaling adopted from FlashVID.
For framewise backbones, $V=TN$; for Qwen3-VL's two-frame
temporal grouping, $V=(T/2)N$.

The first $K$ language-model layers process the $B$ retained
patch tokens. Before zero-based layer $K$, text-to-visual
attention is used to retain $\lceil\eta B\rceil$ patch tokens
for the remaining layers. We use $(K,\eta)=(20,0.30)$ for
the framewise backbones and $(28,0.10)$ for Qwen3-VL,
as summarized in Table~\ref{tab:interfaces}.
The scaling factor and inner-pruning settings are fixed
across datasets and nominal retention levels.
Formatting positions follow the corresponding model interface.
The outer codec-guided selector is question-agnostic.

\begin{table}[tbp]
\centering
\caption{
Visual interfaces and inner-pruning schedules.
The Frames column applies to VideoMME, MVBench, and
LongVideoBench; Motion denotes MotionBench.
$L$ is the number of language-model layers.
Pruning occurs before zero-based layer $K$, after the first
$K$ layers have processed the outer representation.
$\eta$ is the inner visual-token retention fraction.
}
\label{tab:interfaces}
\small
\setlength{\tabcolsep}{4pt}
\renewcommand{\arraystretch}{1.08}
\begin{tabular}{lrrrrrrr}
\toprule
Backbone
& Frames
& Motion
& Grid/unit
& Units/frame
& $L$
& $K$
& $\eta$ \\
\midrule
LLaVA-OneVision-7B
& 32 & 8 & $14\times14$ & 1
& 28 & 20 & 0.30 \\
LLaVA-Video-7B
& 64 & 8 & $13\times13$ & 1
& 28 & 20 & 0.30 \\
InternVL3.5-8B
& 32 & 8 & $16\times16$ & 1
& 36 & 20 & 0.30 \\
Qwen3-VL-8B
& 32 & 8 & $12\times12$ & $1/2$
& 36 & 28 & 0.10 \\
\bottomrule
\end{tabular}
\end{table}

\FloatBarrier

\subsection{Hyperparameters and Configuration Selection}
\label{app:hyperparameters}

\paragraph{Shared settings and sensitivity analysis.}
The reported configuration uses three shared settings:
the packet-allocation mixing weight $\lambda=0.50$,
the P-role attention-exclusion fraction $\delta=0.04$,
and the update-candidate quantile $q=0.70$.
These values are fixed across datasets and nominal retention
ratios. Their sensitivities on LLaVA-OneVision and LLaVA-Video
are examined in Tables~\ref{tab:lambda_ablation},
\ref{tab:attn_exclusion_ratio}, and~\ref{tab:q_sensitivity},
respectively.

For each sensitivity sweep, only the parameter under study
is varied. The four backbone--dataset-specific parameters
$\alpha_{\min}$, $\alpha_{\max}$,
$\tau_{\mathrm{sel}}$, and $\tau_{\mathrm{I-rem}}$
remain fixed at the corresponding full-method values in
Table~\ref{tab:v165_selected_parameters}.
The $\lambda$ sweep keeps $\delta=0.04$, and the $\delta$
sweep keeps $\lambda=0.50$. All other hyperparameters,
nominal token budgets, inner-pruning schedules, and evaluation
settings remain unchanged; no parameter configuration is
reselected for an individual sweep value.

\paragraph{Packet-allocation mixing weight.}
In Eq.~\eqref{eq:codec_packet_allocation}, $\lambda$ interpolates
between uniform frame coverage and allocation according to codec
packet cost. Setting $\lambda=0$ gives uniform P-frame allocation,
whereas larger values place progressively more weight on relative
coding demand. We use $\lambda=0.50$ as an equal mixture of these two
signals. Table~\ref{tab:lambda_ablation} evaluates neighboring values
on both LLaVA-OneVision and LLaVA-Video. The balanced setting gives
the highest mean accuracy across the three retention ratios for both
backbones, although individual ratios can tie with or slightly favor
a neighboring value. We therefore fix $\lambda=0.50$ for all
framewise experiments rather than tuning it separately for each
dataset or retention ratio.

\begin{table}[t]
\centering
\small
\setlength{\tabcolsep}{6pt}
\renewcommand{\arraystretch}{0.95}
\caption{
Sensitivity to the packet mixing weight $\lambda$.
Each entry averages VideoMME, MVBench, MotionBench, and LongVideoBench at the
corresponding nominal retention ratio.
}
\label{tab:lambda_ablation}
\begin{tabular}{lcccc}
\toprule
Backbone & $\lambda$ & 25\% Ret. & 20\% Ret. & 15\% Ret. \\
\midrule
\multirow{5}{*}{LLaVA-OneVision}
& 0.3 & 56.9 & 56.9 & 56.7 \\
& 0.4 & 57.0 & 57.0 & 56.8 \\
& \textbf{0.5} & \textbf{57.2} & \textbf{57.2} & \textbf{57.0} \\
& 0.6 & 56.9 & 56.8 & 56.9 \\
& 0.7 & 56.8 & 56.7 & 56.5 \\
\midrule

\multirow{5}{*}{LLaVA-Video}
& 0.3 & 58.6 & 58.7 & 58.2 \\
& 0.4 & 58.5 & 58.6 & 58.1 \\
& \textbf{0.5} & \textbf{58.9} & \textbf{58.7} & 58.4 \\
& 0.6 & 58.7 & 58.6 & \textbf{58.5} \\
& 0.7 & 58.7 & 58.7 & 58.3 \\
\bottomrule
\end{tabular}
\end{table}

\paragraph{P-frame attention-exclusion fraction.}
Prior work has identified visual attention sinks that receive
disproportionately large attention. Reported examples include
approximately sevenfold attention to propagated ViT sinks
during LLM decoding~\citep{luo2025sink} and a roughly tenfold
contrast between sink and discriminative tokens in a
sink-dominated LLaVA attention head~\citep{chen2026look}.
Related analyses identify sinks directly within visual
encoders through unusually high incoming or CLS-to-patch
attention~\citep{lu2025artifacts}.
Motivated by these observations, we examine the high-attention
tail in the visual-encoder scores used by our method.
We estimate its prevalence and evaluate neighboring exclusion
fractions to select a shared P-role exclusion setting.

To estimate the prevalence of high attention positions,
we perform a separate diagnostic that is not used during inference.
For each frame or native temporal grid, we min--max normalize
the visual-encoder attention scores to obtain
$a^{\mathrm{diag}}_{u,i}\in[0,1]$ and assign integer levels
\begin{equation}
\ell_{u,i}
=
\left\lfloor10a^{\mathrm{diag}}_{u,i}\right\rfloor
\in\{0,1,\ldots,10\}.
\end{equation}
We count positions with $\ell_{u,i}\geq3$, equivalently
$a^{\mathrm{diag}}_{u,i}\geq0.3$, as high attention
positions for this diagnostic. These integer levels describe
normalized attention magnitude rather than a universal
classification of semantic sink tokens.

\begin{figure*}[t]
    \centering
    \includegraphics[width=0.99\textwidth]
    {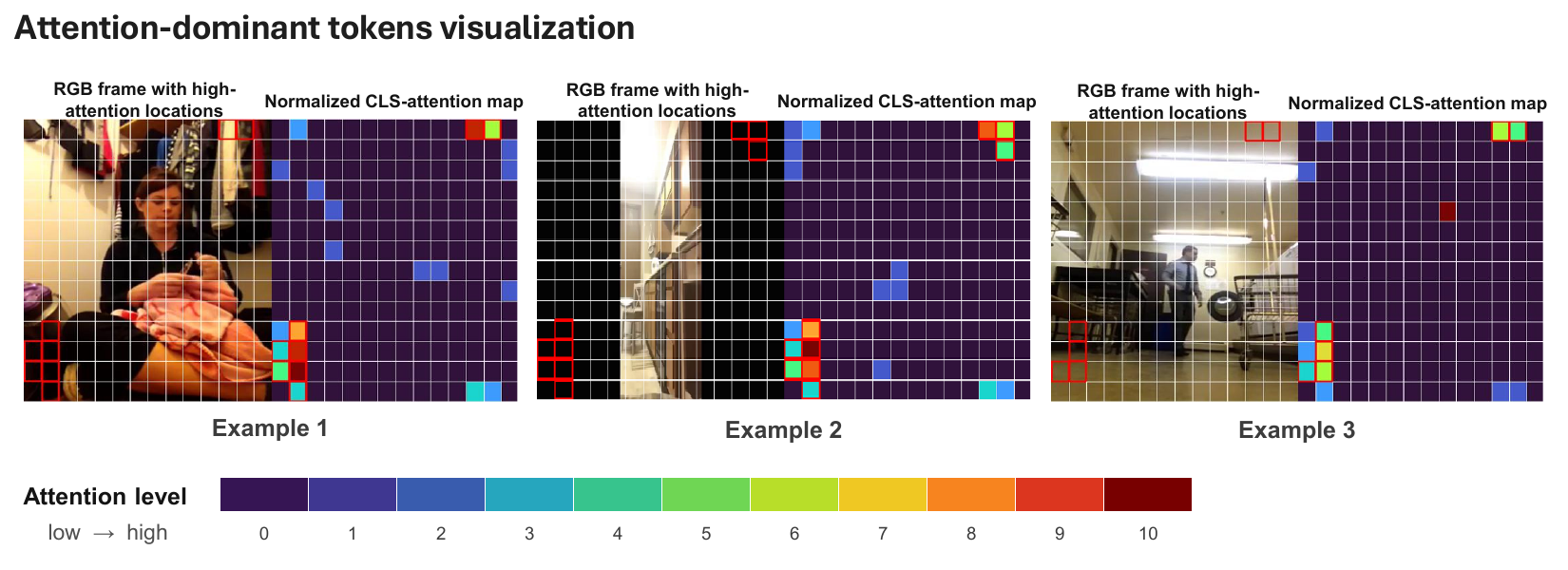}
    \caption{
    Examples of high attention visual positions.
    For each example, the left panel shows the RGB frame with
    high attention positions outlined in red, and the right panel
    shows the corresponding min--max normalized CLS-attention map.
    Colors denote quantized attention levels from 0 (lowest) to 10
    (highest), and red outlines indicate positions with
    $\ell_{u,i}\geq3$.
    }
    \label{fig:high_attention_examples}
\end{figure*}

Figure~\ref{fig:high_attention_examples} illustrates that the
attention distribution contains a sparse but pronounced
high-attention tail, motivating a quantitative estimate of its
prevalence.

We perform this diagnostic on 100 videos for each backbone.
For LLaVA-OneVision, we analyze 3,200 frames and observe on average
9.8 such positions among 196 visual tokens per frame, corresponding
to approximately 5.0\%. For LLaVA-Video, over 6,400 frames, the
corresponding average is 5.5 among 169 tokens, or approximately
3.3\%. For Qwen3-VL, 3,200 source frames map to 1,600 native temporal
feature grids under its temporal patch size $k=2$; across these
$12\times12$ grids, we observe on average 5.8 high attention
positions among 144 physical positions, corresponding to 4.1\%.

Pooling all three diagnostics according to the number of visual
positions gives
\begin{equation}
\frac{
3200\times9.8
+6400\times5.5
+1600\times5.8
}{
3200\times196
+6400\times169
+1600\times144
}
\simeq 3.91\%.
\end{equation}
The consistency across different visual encoder architectures, together
with the pooled prevalence near 4\%, motivates a shared exclusion
fraction of $\delta=0.04$.

The operational rule does not depend on the diagnostic normalization
or an absolute attention threshold. Instead, for each P-frame we
exclude the $\lfloor\delta N\rfloor$ highest-attention positions from
independent root selection. This rank-based rule avoids dependence on
the absolute attention scale of a particular backbone. I-frame
positions remain unrestricted, and excluded P-frame positions remain
eligible to contribute through compatible feature aggregation.

Table~\ref{tab:attn_exclusion_ratio} further compares neighboring
values of $\delta$. The 4\% setting is best or tied for best in all
six backbone--retention combinations, supporting the prevalence-based
choice while showing degradation when either fewer or more
high attention P-frame positions are excluded. We therefore use
$\delta=0.04$ throughout the framewise experiments.

\begin{table}[t]
\centering
\small
\setlength{\tabcolsep}{5pt}
\renewcommand{\arraystretch}{1.05}
\caption{
Sensitivity to the P-frame high-attention exclusion fraction $\delta$.
Each entry averages VideoMME, MVBench, MotionBench, and LongVideoBench.
}
\label{tab:attn_exclusion_ratio}
\begin{tabular}{lcccc}
\toprule
Backbone & Ret. & $\delta=3\%$ & $\delta=4\%$ & $\delta=5\%$ \\
\midrule

\multirow{3}{*}{LLaVA-OneVision}
& 25\% & 56.9 & \textbf{57.2} & 56.8 \\
& 20\% & 56.9 & \textbf{57.2} & 56.9 \\
& 15\% & 56.4 & \textbf{57.0} & 56.5 \\
\midrule

\multirow{3}{*}{LLaVA-Video}
& 25\% & 58.8 & \textbf{58.9} & 58.7 \\
& 20\% & \textbf{58.7} & \textbf{58.7} & \textbf{58.7} \\
& 15\% & 58.2 & \textbf{58.4} & 58.3 \\
\bottomrule
\end{tabular}
\end{table}

\paragraph{Update-candidate quantile.}
The quantile level $q$ controls the initial exposure of
codec-guided P-frame candidates:
\begin{equation}
e_{t,i}
\geq
\max\!\left\{Q_q(\mathbf e_t),\,0.5\right\},
\label{eq:app_candidate_quantile}
\end{equation}
where $Q_q$ denotes the $q$-quantile of the frame's raw update
evidence. Lower values relax this initial gate, whereas higher
values restrict it to positions with stronger codec evidence.
The top-eight union, zero-evidence handling, and GOP-level
candidate supplementation are described in
Appendix~\ref{app:calibration}.

Table~\ref{tab:q_sensitivity} compares $q=0.60$, $0.70$,
and $0.80$ on LLaVA-OneVision and LLaVA-Video.
The setting $q=0.70$ achieves the highest or tied-highest
four-benchmark average at every evaluated backbone--retention
combination. Although $q=0.60$ matches its performance on
LLaVA-Video at 25\% and 20\% retention, $q=0.70$ performs
best on both backbones at 15\% retention.
These results support retaining $q=0.70$ as a shared setting
rather than selecting a separate quantile for each dataset
or retention ratio.

\begin{table}[t]
\centering
\small
\setlength{\tabcolsep}{5pt}
\renewcommand{\arraystretch}{1.05}
\caption{
Sensitivity to the update-candidate quantile $q$.
Each entry reports the equal-weight average accuracy (\%)
over VideoMME, MVBench, MotionBench, and LongVideoBench
at the indicated nominal retention ratio.
The best results in each row are bolded, including ties
at the reported precision.
}
\label{tab:q_sensitivity}
\begin{tabular}{lcccc}
\toprule
Backbone & Ret. & $q=0.60$ & $q=0.70$ & $q=0.80$ \\
\midrule
\multirow{3}{*}{LLaVA-OneVision}
& 25\% & 56.8 & \textbf{57.2} & 56.7 \\
& 20\% & 56.8 & \textbf{57.2} & 57.1 \\
& 15\% & 56.3 & \textbf{57.0} & 56.2 \\
\midrule
\multirow{3}{*}{LLaVA-Video}
& 25\% & \textbf{58.9} & \textbf{58.9} & 58.7 \\
& 20\% & \textbf{58.7} & \textbf{58.7} & 58.5 \\
& 15\% & 58.2 & \textbf{58.4} & 58.0 \\
\bottomrule
\end{tabular}
\end{table}

\paragraph{Other fixed settings.}

The evaluated framewise configuration enables the final
ancestor/global rescue pass with cosine threshold 0.85.
This pass may recover previously unassigned members but
does not guarantee that every discarded token is merged.
Table~\ref{tab:mergepolicy} summarizes the aggregation routes, their precedence,
and acceptance tests; the corresponding member weights are
specified in Appendix~\ref{app:merge}.

\paragraph{Selected numerical configurations.}
Following prior training-free token-compression studies,
we empirically configure inference-time hyperparameters while
keeping all pretrained model weights frozen
~\citep{fan2026flashvid,shao2025holitom}.
Table~\ref{tab:v165_selected_parameters} reports the four searched parameters, selected through
full-benchmark evaluations.
Each backbone--dataset pair uses one configuration shared across
all three nominal retention settings, without budget-specific
reselection.
The shared settings $\lambda$, $\delta$, and $q$ remain fixed
as specified above.
For the compared baselines, we use the author-recommended
method-specific hyperparameters.
For the three framewise backbones, the four searched parameters
operate directly on per-frame token grids; for Qwen3-VL,
the same parameter definitions are applied inside the
source-frame adaptation described in Appendix~\ref{app:qwen}. 
For Qwen3.5-35B-A3B, we directly reuse the Qwen3-VL configurations without additional hyperparameter tuning.

The allocation parameters $\alpha_{\min}$ and
$\alpha_{\max}$ control the provisional P budget and
candidate-exposure floor, respectively.
They do not impose a final hard I:P ratio after global
completion.
The threshold $\tau_{\mathrm{sel}}$ controls selection-time
merging during I-anchor selection and global completion.
The threshold $\tau_{\mathrm{I-rem}}$ controls same-frame
merging associated with I-addition capping and cleanup.
Neither threshold is used by the local pure-diversity
P-root selector, which performs no selection-time merging.

\begin{table}[tbp]
\centering
\caption{
Selected configurations for the four backbones.
Each backbone--dataset configuration is shared across the
15\%, 20\%, and 25\% retention settings.
The packet-allocation coefficient is fixed at $\lambda=0.50$.
}
\label{tab:v165_selected_parameters}
\small
\setlength{\tabcolsep}{6pt}
\renewcommand{\arraystretch}{1.12}
\begin{tabular}{llcccc}
\toprule
Backbone
& Dataset
& $\alpha_{\min}$
& $\alpha_{\max}$
& $\tau_{\mathrm{sel}}$
& $\tau_{\mathrm{I-rem}}$ \\
\midrule

\multirow{4}{*}{LLaVA-OneVision}
& VideoMME       & 1.25 & 2.25 & 0.875 & 0.825 \\
& MVBench        & 1.75 & 2.75 & 0.925 & 0.825 \\
& MotionBench    & 1.75 & 2.75 & 0.925 & 0.825 \\
& LongVideoBench & 1.25 & 2.00 & 0.850 & 0.875 \\
\midrule

\multirow{4}{*}{LLaVA-Video}
& VideoMME       & 1.00 & 2.50 & 0.925 & 0.925 \\
& MVBench        & 1.25 & 2.00 & 0.875 & 0.875 \\
& MotionBench    & 1.75 & 3.25 & 0.925 & 0.875 \\
& LongVideoBench & 1.50 & 2.25 & 0.900 & 0.850 \\
\midrule

\multirow{4}{*}{InternVL3.5}
& VideoMME       & 1.75 & 2.50 & 0.925 & 0.875 \\
& MVBench        & 1.50 & 2.50 & 0.875 & 0.850 \\
& MotionBench    & 2.25 & 3.00 & 0.925 & 0.825 \\
& LongVideoBench & 1.50 & 2.50 & 0.900 & 0.850 \\
\midrule

\multirow{4}{*}{Qwen3-VL}
& VideoMME       & 2.25 & 3.25 & 0.900 & 0.850 \\
& MVBench        & 2.25 & 3.25 & 0.900 & 0.850 \\
& MotionBench    & 2.25 & 3.25 & 0.900 & 0.850 \\
& LongVideoBench & 2.00 & 3.00 & 0.900 & 0.850 \\

\bottomrule
\end{tabular}
\end{table}

\FloatBarrier

\subsection{Benchmark Metrics and Numerical Reporting}
\label{app:metrics}

\paragraph{Benchmark-specific metrics.}
Evaluation uses the benchmark-specific prompts and answer
parsers.
MVBench follows task-level aggregation.
VideoMME reports Short, Medium, Long, and Overall accuracy.
LongVideoBench uses its benchmark evaluator.
MotionBench uses the established valid non-NA population;
invalid or NA annotations are not treated as ordinary
incorrect answers.
Inference or parsing failures on otherwise eligible
questions are not removed merely because the model fails
to answer them.

\paragraph{Average and relative accuracy.}
Let $A_{\mathrm{VM}}$, $A_{\mathrm{MV}}$,
$A_{\mathrm{MB}}$, and $A_{\mathrm{LVB}}$ denote
VideoMME Overall, MVBench, MotionBench, and LongVideoBench
accuracy, respectively.
For each backbone and retention setting, the four-benchmark
macro average is
\begin{equation}
    A_{\mathrm{avg}}
    =
    \frac{
        A_{\mathrm{VM}}
        +A_{\mathrm{MV}}
        +A_{\mathrm{MB}}
        +A_{\mathrm{LVB}}
    }{4}.
\end{equation}
Relative accuracy is defined with respect to the Vanilla
average of the same backbone:
\begin{equation}
    A_{\mathrm{rel}}
    =
    100\,
    \frac{A_{\mathrm{avg}}}
         {A_{\mathrm{avg}}^{\mathrm{Vanilla}}}.
\end{equation}

\subsection{Inference Latency Measurement}
\label{app:latency}

We measure time-to-first-token (TTFT) on LLaVA-OneVision-7B
using a single NVIDIA V100 GPU with batch size one.
The timing set consists of 96 fixed VideoMME videos, with
32 videos from each of the Short, Medium, and Long categories.
Each video uses the 32-frame input setting described in
Appendix~A.1.
We average three repeated measurements for each video and
report the mean over the 96 videos.
All compared methods use the same timing inputs and measurement
boundary.

TTFT is measured as wall-clock time from submitting the prepared
inputs to the model, before vision encoding, until the first
generated token is returned to the CPU.
The timed interval includes visual encoding and projection,
online token compression where applicable, LLM prefilling,
and first-token generation and return.
Video decoding, frame preparation, and offline codec-sidecar
generation are outside this interval.
The reported metric therefore characterizes model-inference
latency with prepared inputs, rather than cold-start latency
from a raw video file.

\section{Detailed Selection and Aggregation}
\subsection{Score Calibration and Candidate Construction}
\label{app:calibration}

\paragraph{Visual attention extraction.}
We use the same backbone-specific visual-attention extraction
procedure as FlashVID~\citep{fan2026flashvid}.
For encoders with an explicit CLS token, the score is derived
from CLS-to-patch attention. For encoders without a CLS token,
a CLS-equivalent score is obtained by averaging the attention
received by each visual token within its frame or native
temporal grid. We refer to both cases as visual-encoder
attention scores.

\paragraph{Ordinal calibration.}
After replacing nonfinite entries by zero, let
$\operatorname{rank}^{\downarrow}(v_i)\in\{1,\ldots,N\}$ be the
stable, descending, one-based ordinal rank. The implementation uses
\begin{equation}
 \mathcal I(v_i)
 =-\log\frac{\operatorname{rank}^{\downarrow}(v_i)+1}{N+1}.
 \label{eq:app_ordinal_calibration}
\end{equation}
A vector with range below $\varepsilon=10^{-6}$ receives zero
information scores. In a nonconstant vector, equal values are ordered
by their original indices; this ordinal calibration does not assign
identical scores to all tied values.

\paragraph{I-frame appearance anchors.}
Let $\mathcal N_\varepsilon(\mathbf a)$ denote within-frame min--max
normalization with $\varepsilon$ added to the denominator, returning
zero when the range is below $\varepsilon$. Attention is sanitized
and clipped to nonnegative values before calibration. Define
\begin{align}
 c_{t,i}
 &=\mathcal I(a_{t,i})
   \left(10^6\max\{\mathcal N_\varepsilon(\mathbf a_t)_i,
                         \varepsilon\}\right)^\beta,\\
 \widetilde a_{t,i}
 &=\begin{cases}
  1, & \max_j c_{t,j}\leq0,\\
  \displaystyle\max\!\left\{
   \frac{c_{t,i}-\min_j c_{t,j}}
        {\max_j c_{t,j}-\min_j c_{t,j}+\varepsilon},
   \varepsilon\right\}, & \text{otherwise}.
 \end{cases}
 \label{eq:app_attention_calibration}
\end{align}
We use $\beta=1$. Equation~\eqref{eq:codec_i_score} initializes
the first anchor using calibrated attention and nearest-neighbor
distinctiveness within the frame. Let $\mathcal S_t^I$ denote
the currently accepted I-frame anchors. After the first anchor,
each remaining candidate is scored by
\begin{equation}
J_{t,i}^{I}(\mathcal S_t^I)
=
\widetilde a_{t,i}
\max\!\left\{
\min_{w\in\mathcal S_t^I}d\bigl((t,i),w\bigr),
\varepsilon
\right\}.
\end{equation}
The diversity term is updated after each accepted anchor.
A proposed candidate whose maximum cosine similarity to an
accepted same-frame anchor reaches $\tau_{\mathrm{sel}}$
is recorded for merging rather than retained independently.
Recorded members do not consume anchor slots or become
diversity seeds. Selection continues until the offered budget
is reached or no eligible candidates remain.
All similarity checks use the original, unaggregated features.

\paragraph{Camera compensation.}
The affine camera-motion fit initially uses finite-motion positions
at or below the 60th residual percentile. If fewer than eight such
positions are available, all finite-motion positions are used. With
fewer than eight finite-motion positions, the implementation uses
median-motion subtraction. Otherwise, 96 batched three-point RANSAC
hypotheses are evaluated with a 2.5-pixel inlier threshold and random
seed 12345. The best valid inlier set is refitted; degenerate cases
use a guarded least-squares fit. The original motion vectors, not
the compensated vectors, define codec parents.

\paragraph{Calibrated predictive-update score.}
For each source P-frame, we separately calibrate the residual
cue and camera-compensated motion using
Eq.~\eqref{eq:app_ordinal_calibration}, and define
\begin{equation}
s_{t,i}^{P}
=
\mathcal I(r_{t,i})
+
\mathcal I(o_{t,i}).
\label{eq:app_predictive_score}
\end{equation}
Each calibration is computed over the spatial positions of
the corresponding source frame. For a token indexed by
$v=(t,i)$, we write $s_v^P=s_{t,i}^P$.
This score supplies future-reference support and the predictive
scores used in background aggregation. Candidate exposure
instead uses the raw evidence $e_{t,i}=r_{t,i}+o_{t,i}$,
and frame-local P-frame diversity selection remains unweighted.

\paragraph{P-frame candidate exposure.}
Let $e_{t,i}=r_{t,i}+o_{t,i}$, using the residual notation of
Eq.~\eqref{eq:codec_update}. For a frame with positive raw evidence,
the initial pool contains positions satisfying
\begin{equation}
 e_{t,i}\geq\max\{Q_{0.70}(\mathbf e_t),0.5\},
\end{equation}
together with its top-$\min(8,N)$ raw-evidence positions. A frame
with entirely zero evidence initially contributes no candidates.
If the pooled GOP candidates fall below the exposure floor
$F_g^P$, additional positions are taken in descending raw-evidence
order from the remaining P positions. This supplementation can
include zero-evidence positions. 
Let $\mathcal A_t$ denote the resulting pre-exclusion pool and
$\mathcal C_t=\mathcal A_t\setminus\mathcal E_t$ its root-eligible
subset. Excluded positions remain available as aggregation members.
Sensitivity to the quantile level is reported in
Table~\ref{tab:q_sensitivity}.

\paragraph{P-frame diversity selection.}
The local P selector retains exactly
$k_t=\min\{b_t^P,|\mathcal C_t|\}$ representatives. When
$0<k_t<|\mathcal C_t|$, it uses
Eq.~\eqref{eq:codec_p_diversity}: the first representative maximizes
mean cosine distance to the other eligible candidates, and later
representatives maximize minimum distance to the already selected
representatives of the same P-frame. This stage uses no attention or
codec-score weighting, no I-anchor or earlier-P-frame seed, and no
selection-time merging. When $k_t=|\mathcal C_t|$, the entire eligible
pool is retained without greedy traversal. Ties in the traversal
favor the first candidate in ascending original-index order.

\subsection{GOP Bounds, Integer Allocation, and Completion}
\label{app:allocation}

\paragraph{Provisional allocation.}
GOP budgets are proportional to their original token capacities.
Integer allocation first takes the floors and then distributes the
remaining slots by descending fractional remainder, breaking ties
by larger GOP capacity and then earlier GOP order. The allocated
budgets sum to $B$. The default I-frame attention reservation is
$\lceil N\rho_v\rceil$, clipped by the GOP budget and the frame's
spatial capacity. This is an offered budget, not a guaranteed number
of accepted anchors.

For a GOP with $n_g^P$ P-frames and $A_g$ accepted I anchors, the
provisional P cap and candidate-exposure floor are
\begin{align}
 C_g^P&=\clip\!\left(
 \left\lfloor\frac{n_g^PB_g}{n_g^P+\alpha_{\min}}\right\rfloor,
 0,B_g-A_g\right),\\
 F_g^P&=\clip\!\left(
 \left\lceil\frac{n_g^PB_g}{n_g^P+\alpha_{\max}}\right\rceil,
 0,C_g^P\right).
\end{align}
These are provisional constraints, not a final hard I:P ratio.
The released full-method allocator fixes $\lambda=0.50$ in
Eq.~\eqref{eq:codec_packet_allocation}. Capacity-bounded water filling is
followed by largest-remainder rounding, with ties resolved by larger
weight and then earlier frame index. Frame capacity counts all
$N-\lfloor0.04N\rfloor$ root-eligible P positions, not only the
smaller codec candidate pool. The allocated budgets sum to $C_g^P$; an infeasible
cap raises an error. A local P budget can remain unused because its
eligible pool is smaller than the budget.

\paragraph{Update-guided reference recovery.}
Let $\operatorname{anc}(v)$ denote the I-frame ancestor of
a predictive position $v$, obtained by following codec
prediction links. Using the calibrated update score in
Eq.~\eqref{eq:app_predictive_score}, the support for an
I-frame position $w$ is
\begin{equation}
h_w
=
\max_{v:\operatorname{anc}(v)=w}s_v^P,
\label{eq:app_future_support}
\end{equation}
with zero support when no valid predictive descendant exists.
The implementation computes this map through chronological
parent ownership and scatter-maximum aggregation.

The candidate pool $\mathcal U_I^+$ contains non-retained
I-frame positions satisfying $h_w>h_{\min}$, with
$h_{\min}=0$. Eligibility uses the original, undilated support
map. Unlike final completion, this pool does not exclude
every previously considered position: an unretained I-frame
position may be reconsidered when supported by later updates.

At each proposal, let $\mathcal U_I^+$ contain the remaining
eligible candidates and let $\mathcal S$ contain all currently
retained representatives. The next candidate is
\begin{equation}
v^*
=
\arg\max_{v\in\mathcal U_I^+}
\min_{w\in\mathcal S}d(v,w).
\end{equation}
Support determines candidate eligibility but does not weight
this diversity objective. Same-frame proposals
with cosine similarity at least $\tau_{\mathrm{sel}}$ are recorded
for merging rather than retained independently. Proposed I additions
are then capped per frame at
$\lceil\gamma|\mathcal S_t^{I,0}|\rceil$, with $\gamma=1$ by default.
Excess proposals can be recorded for same-frame merging at
$\tau_{\mathrm{I-rem}}$. A subsequent same-frame cleanup removes
retained I additions whose similarity to another retained
representative reaches that threshold, releasing their slots for
final completion. 

\paragraph{Video-global completion.}
Remaining capacity is shared across the video rather than forced
back into the local frame or GOP that left it unused. The candidate
pool excludes retained positions, previously processed positions,
and recorded merge sources. It can include P positions outside the
original codec-gated pools. Candidates compete by unweighted
max--min diversity against all retained representatives; compatible
same-frame duplicates are recorded for merging at
$\tau_{\mathrm{sel}}$. Attention-excluded P positions may be processed
as merge members but can never become independent representatives.

The I-anchor and global selection routines use full-dimensional
features. Global candidates use uniform
calibration, while local P selection uses a separate framewise
routine.

\subsection{Merge Routes and Precedence}
\label{app:merge}

Aggregation starts only after the final representative set has
been fixed and follows the route precedence summarized in Table~\ref{tab:mergepolicy}. 
Every similarity decision uses original token features,
not progressively averaged representatives. Recorded assignments
are applied only if the source is not a retained representative,
the destination is still retained, and the source has not already
been assigned. Invalid recorded assignments are skipped; their
sources may still be considered by later routes.

\begin{table}[h]
\centering
\caption{Aggregation routes in execution order for the reported experiments.
Local distance is Chebyshev distance on the token grid.}
\label{tab:mergepolicy}
\small
\setlength{\tabcolsep}{4pt}
\begin{tabular}{p{0.3\linewidth}p{0.65\linewidth}}
\toprule
Source / stage & Destination and acceptance condition\\
\midrule

Recorded assignment
& Valid same-frame assignment from I-anchor selection, global
selection, or I-addition cleanup. Selection uses
$\tau_{\mathrm{sel}}$; I-addition cleanup uses
$\tau_{\mathrm{I-rem}}$. Local P selection records none.
\\

Remaining I position
& Most similar same-frame representative; cosine $\geq0.85$ and
grid distance $\leq4$.
\\

Unselected P codec candidate
& Most similar same-frame P representative; cosine $\geq0.80$
within distance 4, otherwise $\geq0.92$. The candidate pool includes
attention-excluded positions.
\\

Predictable P background
& Outside the codec candidate pool and at or below the video-wide
score gate; follow codec parents to the first retained ancestor and
require source--destination cosine $\geq0.80$.
\\

\bottomrule
\end{tabular}
\end{table}

The background score gate is the 65th percentile over the full
video's unified score vector. P positions use $s_v^P$; I positions
use the sum of ordinal information from attention, a density-peak
score, and spatially pooled future support. The default density
score uses seven nearest neighbors and support pooling uses a
$3\times3$ maximum filter. This composite affects the shared merge
gate, not the I-anchor ranking or the unweighted reference-completion
objective.

All accepted assignments must satisfy the corresponding
source-to-destination similarity criterion.
Final coverage is applied to positions that remain unassigned
after the preceding routes. A source is discarded if no
compatible destination is found.
Accepted members use unit weights, except for the predictable
P-background route, which uses
$\omega_{vw}=\operatorname{clip}(\exp(-s_v^P),10^{-6},1)$.
Each accepted non-representative contributes at most once to
the weighted average in Eq.~(6), and the retained representative
itself has unit weight.












\section{Qwen Model Source-Frame Adaptation}
\label{app:qwen}

The adapter uses Qwen's native temporal patch
size $k=2$, without duplicating input frames or splitting a
fused feature map into independent visual units.
Inputs are prepared at $384\times384$ with no further processor
resize. The $24\times24$ patch grid is spatially merged into
$12\times12$ native features per temporal unit.
The standard 32-source-frame setting therefore produces
16 native visual grids; MotionBench uses eight source frames
and produces four grids. Subsequent compression operates on
these native feature positions.

\paragraph{Source-frame ledger and physical roots.}
Let $N=144$ denote the number of native positions per temporal
unit. Each source frame contributes $N/2$ positions of
bookkeeping capacity. Source GOP budgets are allocated
proportionally to their source-frame lengths, with integer
allocation preserving the fixed video-level retention budget.
The final budget counts unique physical positions, not source
records.

The half-grid credit is an accounting weight rather than a
requirement that both members of a temporal unit receive equal
numbers of retained roots. Their realized allocations depend
on codec roles, GOP budgets, candidate availability, and roots
already retained. All source-role selections operate on the
same fused features and share a global retained-root set.
A position retained by an earlier role is passed as a
preselected representative to subsequent selection calls and
cannot consume another retained slot.

\paragraph{Codec evidence and source provenance.}
Codec scores, candidate masks, and prediction relationships
are constructed on the source timeline before projection.
Candidate records that map to the same physical position
retain their contributing source identities. During local
selection for a source P-frame, only candidates attributable
to that frame are eligible, and calibration uses that frame's
own codec scores. 

Prediction links are also resolved on the source timeline.
When a link maps within the same temporal unit, the source
ancestor chain is followed before constructing a surviving
link to an earlier physical unit. In particular, the P member
of a PI unit remains assigned to the preceding source GOP
and cannot provide future support to the new I-frame.

\paragraph{Reference and predictive selection.}
Source GOPs are processed in temporal order. For each GOP,
the source I-frame first selects reference anchors on its
mapped native grid, conditioned on the roots already retained.
The provisional predictive budget is then computed using the
source P-frame count and the same I:P-bound formulation as the
framewise method, with the parameters reported in
Table~\ref{tab:v165_selected_parameters}.

All source P-frames participate in this stage, including the
P members of IP and PI units. Thus IP supports both an I role
and a P role on one fused grid. In PI, the old-GOP P role and
the new-GOP I role are processed within their respective source
GOPs. For II, both source I-frames retain their own reference
selection opportunities on the same physical grid.

P candidates are assembled within each source GOP, including
provenance-preserving floor completion. The allocator
distributes the GOP's provisional predictive budget among
individual source P-frames using their individual packet costs
$q_t$; it does not replace the two costs of a PP unit with
$q_{2u}+q_{2u+1}$. The allocator retains the configured mixture
of uniform and robust packet-bit weighting.

Source P-frames are then processed in temporal order. Each
local selection uses its assigned cap and its own candidate
provenance and calibration. Its diversity seed contains all
physical roots retained so far, including representatives
selected by preceding P-frame roles. Newly selected roots
are immediately added to this shared set. Unspent local caps
are left for the subsequent video-global completion stages.

\paragraph{Role-dependent attention exclusion.}
During selection for any source P-frame, the highest-attention
$\lfloor0.04N\rfloor=5$ positions of its native grid are
ineligible as new P roots. This leaves 139 positions before
candidate, provenance, and already-selected-root restrictions.

For PP units, this exclusion remains active throughout root
selection, including global completion. For mixed IP and PI
units, it is applied only during their P-role selection:
the same positions remain available to their I roles and to
global completion. Exclusion concerns root eligibility, not
whether a position can contribute as a merged member.

In the evaluated implementation, the provisional-cap allocator
is passed the nominal per-source candidate-domain capacity
$N=144$; attention exclusion is enforced by the selector.
Consequently, a provisional cap need not be fully consumed.

\paragraph{Update-guided reference recovery.}
After source-ledger reference and predictive selection,
remaining video-level capacity enters I-remaining selection.
A physical position in an I-containing unit is eligible when
its projected future support exceeds the configured threshold
and it has not already been retained.

The evaluated support mapping preserves source-I attribution.
For II, support is traced separately to each source I-frame
and combined by a pointwise maximum after mapping. For IP,
support from later P descendants outside the current temporal
unit is primary; internal-P support is used only when the
mapped later-support pool is empty. The IP configuration uses
candidate-gated source support. For PI, only valid later
descendants of the new I-frame contribute; its old-GOP P
member is excluded from that support.

I-remaining selection uses uniform calibration and is seeded
with the already retained physical roots. The selected
additions are capped per native reference unit according to
the number of initial attention anchors retained there.
They then undergo the same-unit root-similarity cleanup,
using $\tau_{\mathrm{I\text{-}rem}}$. Positions released by
this cleanup do not increase the final retention budget.

\paragraph{Global completion and aggregation.}
Any capacity still remaining is filled from native positions
that are neither retained, already processed, nor designated
as forced-merge sources. The persistent PP attention-exclusion
mask remains active during this stage; mixed-unit P-role masks
do not become global exclusions.

The adapter requires the final root set to contain exactly
the requested number of unique native positions. Main-branch
aggregation, including the configured root-fixed GOP coverage
aggregation, assigns eligible non-root features to the
selected representatives without increasing the root count.

\section{Supplementary Ablation Protocol}
\label{app:ablation}
\paragraph{Core controls.}
The ablations in Table~\ref{tab:abaltion} use LLaVA-Video
and report the equal-weight average over VideoMME, MVBench,
MotionBench, and LongVideoBench at each retention setting.
All controls preserve the paired inputs, nominal outer token
budget, inner-pruning schedule, and evaluator.

Attention-based P selection replaces within-frame diversity
with descending-attention selection within the same eligible
candidate pool $\mathcal C_t=\mathcal A_t\setminus\mathcal E_t$,
subject to the same P-frame budget.

Without update-guided P candidates replaces $\mathcal A_t$
with the complete P-frame grid. Diversity selection is then
applied to positions outside the unchanged attention-exclusion
set $\mathcal E_t$. The budget-allocation and aggregation
rules remain unchanged.

Uniform P-frame allocation replaces packet-dependent weights
with equal weights while retaining the GOP P cap and legal
capacities. The no-Update-guided-reference-recovery control removes
the support-gated I-completion stage while preserving initial
I anchors and final video-global completion.

\paragraph{Sink policy and rate.}
The attention-policy controls remove exclusion, extend it to both
I and P frames, or replace it with equal-count random exclusion on
P frames. Random masks are matched over the complete frame grid,
not only over the codec-gated pool. Independent-token eligibility
is distinguished from aggregation membership in every control.
Floor rounding excludes seven positions on a
$14\times14$ grid, six on a $13\times13$ grid, ten on a
$16\times16$ grid, and five on a $12\times12$ grid. These counts
specify the intervention and are not estimates of a universal
visual-sink frequency.

\section{Additional Generalization Experiments}
\label{app:additional_exp}

To further evaluate the robustness and generalizability of CoGCo beyond the primary per-dataset VideoQA evaluations, we report three additional sets of experiments: (1) cross-dataset evaluations with a single shared parameter preset per backbone, (2) transfer to non-QA and temporal grounding tasks including detailed video captioning, and (3) extended evaluation with 128 and 256 input frames.

\subsection{Shared Configuration Across Datasets}
\label{app:shared_config}

While Table~\ref{tab:v165_selected_parameters} reports dataset-specific parameter tuples to reflect fine-grained adaptation to varying video durations and motion densities across benchmarks, practical deployment benefits from a single preset configuration without per-dataset calibration. To test whether CoGCo's performance depends on dataset-specific tuning, we re-evaluate all three framewise backbones using one fixed default configuration per backbone across all four benchmarks and all three retention ratios. Specifically, the fixed $(\alpha_{\min}, \alpha_{\max}, \tau_{\mathrm{sel}}, \tau_{\mathrm{I\text{-}rem}})$ tuples are $(1.25, 2.00, 0.850, 0.875)$ for LLaVA-OneVision, $(1.50, 2.25, 0.900, 0.850)$ for LLaVA-Video, and $(1.50, 2.50, 0.875, 0.850)$ for InternVL3.5, while keeping $\lambda=0.50$, $\delta=0.04$, and $q=0.70$ unchanged.

As shown in Table~\ref{tab:shared_config}, the single shared configuration preserves CoGCo's advantage over both FlashVID and UniComp across all nine backbone--budget averages, with a mean absolute difference of only $0.09$ percentage points (mean $-0.06$ points; largest decrease $0.23$ points) relative to the per-dataset configurations in Table~\ref{tab:main}.

\begin{table}[t]
\centering
\caption{Four-benchmark macro-average accuracy (\%) using a single shared configuration per backbone across VideoMME, MVBench, MotionBench, and LongVideoBench. Values in parentheses denote differences relative to the dataset-specific configurations in Table~\ref{tab:main}.}
\label{tab:shared_config}
\small
\begin{tabular}{llccc}
\toprule
Backbone & Method & 25\% Ret. & 20\% Ret. & 15\% Ret. \\
\midrule
\multirow{3}{*}{LLaVA-OneVision} 
& FlashVID & 56.7 & 56.6 & 56.5 \\
& UniComp & 56.4 & 56.1 & 55.6 \\
& \textbf{CoGCo (shared)} & \textbf{57.2} (+0.02) & \textbf{57.0} ($-$0.23) & \textbf{57.0} ($-$0.04) \\
\midrule
\multirow{3}{*}{LLaVA-Video} 
& FlashVID & 58.5 & 58.3 & 58.3 \\
& UniComp & 57.8 & 57.3 & 56.8 \\
& \textbf{CoGCo (shared)} & \textbf{58.9} ($-$0.01) & \textbf{58.6} ($-$0.08) & \textbf{58.4} ($-$0.05) \\
\midrule
\multirow{3}{*}{InternVL3.5} 
& FlashVID & 60.5 & 59.5 & 59.4 \\
& UniComp & 60.6 & 60.1 & 59.1 \\
& \textbf{CoGCo (shared)} & \textbf{61.8} ($-$0.04) & \textbf{61.2} (+0.14) & \textbf{60.1} ($-$0.21) \\
\bottomrule
\end{tabular}
\end{table}

\subsection{Generalization Beyond VideoQA and Grounding: Detailed Captioning}
\label{app:beyond_qa}

To further verify that codec-guided compression preserves rich descriptive details beyond VideoQA, we evaluate dense video captioning on VideoDetailCaption (with LLaVA-OneVision-7B and InternVL3.5-8B) without task-specific parameter tuning.



\paragraph{Detailed Video Captioning.}
Table~\ref{tab:detail_caption} summarizes the open-ended captioning scores on VideoDetailCaption. CoGCo consistently outperforms FlashVID across all three retention budgets on InternVL3.5-8B ($+0.03$ to $+0.07$ points) and surpasses FlashVID on LLaVA-OneVision-7B at the tighter 20\% and 15\% retention settings, yielding higher backbone-average scores at both 20\% ($3.03$ vs.\ $2.99$) and 15\% ($2.95$ vs.\ $2.94$) budgets.

\begin{table}[h]
\centering
\caption{Detailed video captioning scores on VideoDetailCaption across 25\%, 20\%, and 15\% retention ratios.}
\label{tab:detail_caption}
\small
\begin{tabular}{lcccc}
\toprule
Method & Retention & LLaVA-OneVision-7B & InternVL3.5-8B & Average \\
\midrule
Full Tokens & 100\% & 3.36 & 3.29 & 3.33 \\
\midrule
FlashVID & 25\% & \textbf{3.08} & 2.96 & \textbf{3.02} \\
\textbf{CoGCo} & 25\% & 3.02 & \textbf{2.99} & 3.01 \\
\midrule
FlashVID & 20\% & 3.05 & 2.93 & 2.99 \\
\textbf{CoGCo} & 20\% & \textbf{3.06} & \textbf{3.00} & \textbf{3.03} \\
\midrule
FlashVID & 15\% & 2.97 & 2.90 & 2.94 \\
\textbf{CoGCo} & 15\% & \textbf{2.98} & \textbf{2.92} & \textbf{2.95} \\
\bottomrule
\end{tabular}
\end{table}

\subsection{Extended Evaluation with More Input Frames}
\label{app:extended_frames}

To examine CoGCo under denser temporal sampling, we extend the
evaluation to 128 and 256 input frames on VideoMME-Long and
LongVideoBench, using LLaVA-OneVision-7B and InternVL3.5-8B as
backbones. Table~\ref{tab:extended_frames} reports the accuracy
of CoGCo and FlashVID at retention settings of 25\%, 20\%, and
15\%. The average is computed over the four reported
backbone--benchmark combinations.

CoGCo consistently surpasses FlashVID in average accuracy across
all six frame-count and retention settings, with gains ranging
from 0.6 to 1.2 percentage points. For each frame count, the
largest average gain occurs at the tightest 15\% retention
setting. The advantage is particularly pronounced on
VideoMME-Long with InternVL3.5, where CoGCo improves accuracy
by up to 4.6 points across the evaluated settings. These results
demonstrate that CoGCo remains effective with more densely
sampled input frames, although the gains vary across individual
backbone--benchmark combinations.

\begin{table}[t]
    \centering
    \caption{
        Accuracy comparison with 128 and 256 input frames on
        VideoMME-Long and LongVideoBench.
    }
    \label{tab:extended_frames}
    \resizebox{\linewidth}{!}{%
    \begin{tabular}{cc l cc cc c}
        \toprule
        \multirow{2}{*}{Frames}
        & \multirow{2}{*}{Ret.}
        & \multirow{2}{*}{Method}
        & \multicolumn{2}{c}{VideoMME-Long}
        & \multicolumn{2}{c}{LongVideoBench}
        & \multirow{2}{*}{Avg.} \\
        \cmidrule(lr){4-5}
        \cmidrule(lr){6-7}
        & & & LLaVA-OneVision & InternVL & LLaVA-OneVision & InternVL & \\
        \midrule

        \multirow{6}{*}{128}
        & \multirow{2}{*}{25\%}
        & FlashVID & 49.4 & 52.8 & \textbf{58.4} & \textbf{61.1} & 55.4 \\
        & & CoGCo  & \textbf{51.0} & \textbf{55.9} & 57.9 & 60.9 & \textbf{56.4} \\
        \cmidrule(lr){2-8}
        & \multirow{2}{*}{20\%}
        & FlashVID & \textbf{51.0} & 52.4 & 57.5 & \textbf{60.8} & 55.4 \\
        & & CoGCo  & 49.8 & \textbf{56.3} & \textbf{58.8} & 60.1 & \textbf{56.3} \\
        \cmidrule(lr){2-8}
        & \multirow{2}{*}{15\%}
        & FlashVID & 49.5 & 51.7 & \textbf{58.0} & 59.7 & 54.7 \\
        & & CoGCo  & \textbf{50.9} & \textbf{54.9} & 57.8 & \textbf{59.9} & \textbf{55.9} \\
        \midrule

        \multirow{6}{*}{256}
        & \multirow{2}{*}{25\%}
        & FlashVID & \textbf{50.6} & 53.2 & \textbf{57.7} & \textbf{62.0} & 55.9 \\
        & & CoGCo  & 50.3 & \textbf{56.4} & \textbf{57.7} & 61.6 & \textbf{56.5} \\
        \cmidrule(lr){2-8}
        & \multirow{2}{*}{20\%}
        & FlashVID & 50.7 & 53.8 & 57.1 & 61.6 & 55.8 \\
        & & CoGCo  & \textbf{50.9} & \textbf{55.9} & \textbf{58.5} & \textbf{61.7} & \textbf{56.8} \\
        \cmidrule(lr){2-8}
        & \multirow{2}{*}{15\%}
        & FlashVID & \textbf{50.3} & 51.6 & 57.8 & \textbf{62.0} & 55.4 \\
        & & CoGCo  & \textbf{50.3} & \textbf{56.2} & \textbf{58.4} & 60.9 & \textbf{56.5} \\
        \bottomrule
    \end{tabular}%
    }
\end{table}

\section{Limitations and Discussion}
\label{sec:limitations}


\paragraph{Reliability and scope of codec cues.}
Codec motion vectors are produced for predictive coding rather
than precise object correspondence~\citep{shou2019dmcnet}.
Noisy or coarse displacements can affect both update evidence
and proposed reference links. We combine camera-compensated
motion and residual cues with feature diversity and
feature-checked aggregation, but these mechanisms do not make
codec links exact semantic correspondences.
The reported experiments use prepared H.264 streams with
I/P prediction and no B-frames. Robustness across alternative
coding configurations and reference structures remains to be
evaluated.

\vspace{-1mm}
\paragraph{Accuracy across compression budgets.}
Changing the token budget can alter reference--update allocation,
the selected representatives, and the features aggregated into
each representative. Representations at different budgets are
therefore not necessarily nested, nor is frozen-model answer
accuracy constrained to improve monotonically with token count.
These changes offer a possible explanation for the nonmonotonic
entries in Table~\ref{tab:main}, but the aggregate results alone
do not identify which representation changes help or harm
individual predictions.

\vspace{-1mm}
\paragraph{Offline processing and future extensions.}
The current method is evaluated for offline video understanding.
Its budget allocation, update-guided reference recovery,
and global completion use information from the available clip.
A streaming extension would require support accumulated from
observed frames, online budget allocation, and bounded memory,
building on causal token-compression approaches
~\citep{chen2026streamingtom}.
The reference--update organization provides a potential basis
for such an extension, but its streaming effectiveness has not
been evaluated here. Extending codec-guided allocation to
audio--visual models would additionally require modality-specific
cues and preservation of cross-modal temporal alignment.

\end{document}